\documentclass[11pt]{article}

\usepackage[preprint]{acl}
\usepackage{times}
\usepackage{latexsym}
\usepackage[T1]{fontenc}
\usepackage[utf8]{inputenc}
\usepackage{microtype}
\usepackage{inconsolata}
\usepackage{amsmath,amssymb,mathtools}
\usepackage{booktabs,tabularx,array,multirow,colortbl}
\usepackage{graphicx}
\usepackage{float}
\usepackage{placeins}
\usepackage{tikz}
\usetikzlibrary{arrows.meta,positioning,calc,fit,shapes.geometric,decorations.pathreplacing}

\definecolor{deepblue}{HTML}{24527A}
\definecolor{midblue}{HTML}{5B8DB8}
\definecolor{lightblue}{HTML}{E8F1F8}
\definecolor{orange}{HTML}{C96A2B}
\definecolor{lightorange}{HTML}{F9EBDD}
\definecolor{deepgray}{HTML}{3F4650}
\definecolor{midgray}{HTML}{7A828C}
\definecolor{lightgray}{HTML}{F1F2F4}
\definecolor{green}{HTML}{477A5B}
\definecolor{lightgreen}{HTML}{E7F1EA}
\definecolor{red}{HTML}{A34A4A}
\definecolor{spectrumred}{HTML}{B64645}
\definecolor{spectrumorange}{HTML}{D36B24}
\definecolor{spectrumyellow}{HTML}{B68A00}
\definecolor{spectrumgreen}{HTML}{3F8A5B}
\definecolor{spectrumblue}{HTML}{3B72B9}
\definecolor{spectrumindigo}{HTML}{5457A6}
\definecolor{spectrumviolet}{HTML}{7B4FA3}
\definecolor{evidencegreen}{HTML}{2E7D4F}
\definecolor{evidenceamber}{HTML}{B77900}
\definecolor{evidencered}{HTML}{A33F49}
\definecolor{claimsink}{HTML}{25231F}
\definecolor{claimsmid}{HTML}{73706A}
\definecolor{tableheader}{HTML}{243532}
\definecolor{tablesupport}{HTML}{16766F}
\definecolor{tableevidencemixed}{HTML}{C6942F}
\definecolor{tableagainst}{HTML}{B54D5A}
\definecolor{tableoutline}{HTML}{91A39F}
\definecolor{cginput}{HTML}{2563EB}
\definecolor{cglocus}{HTML}{0891B2}
\definecolor{cgexpected}{HTML}{059669}
\definecolor{cgmodel}{HTML}{7C3AED}
\definecolor{cgsource}{HTML}{D97706}
\definecolor{cgtarget}{HTML}{DC2626}

\newcommand{\EvidenceSquare}[3]{%
  \begingroup
  \ifcase#1\def\evhalf{0mm}
  \or\def\evhalf{0.87mm}
  \or\def\evhalf{1.23mm}
  \else\def\evhalf{1.50mm}
  \fi
  \tikz[baseline=-0.55ex]{%
    \draw[draw=tableoutline,line width=.22pt]
      (-1.68mm,-1.68mm) rectangle (1.68mm,1.68mm);
    \ifnum#1>0\relax
      \path[fill=#2,draw=#2,line width=.12pt]
        (-\evhalf,-\evhalf) rectangle (\evhalf,\evhalf);
      #3%
    \fi
  }%
  \endgroup
}
\newcommand{\EvSupport}[1]{\EvidenceSquare{#1}{tablesupport}{}}
\newcommand{\EvMixed}[1]{%
  \EvidenceSquare{#1}{tableevidencemixed}{%
    \draw[white,line width=.28pt]
      (-\evhalf,-\evhalf)--(\evhalf,\evhalf);}}
\newcommand{\EvAgainst}[1]{%
  \EvidenceSquare{#1}{tableagainst}{%
    \draw[white,line width=.30pt]
      (-\evhalf,-\evhalf)--(\evhalf,\evhalf)
      (-\evhalf,\evhalf)--(\evhalf,-\evhalf);}}
\newcommand{\EvUntested}{\EvidenceSquare{0}{tableoutline}{}}

\newcommand{\ECRow}[2]{%
  \addlinespace[.5pt]%
  \rowcolor{tableheader}%
  \multicolumn{11}{@{}l@{}}{%
    \hspace{2pt}\color{white}\bfseries
    \rule{0pt}{2.25ex}#2%
  }\\[-0.15ex]%
}

\hypersetup{pdftitle={Linear? Representation? Hypothesis?},pdfauthor={Benjamin Heinzerling and Kentaro Inui}}

\newcommand{\LRH}{LRH}

\newcommand{\R}{\mathbb{R}}
\newcommand{\E}{\mathbb{E}}

\makeatletter
\newcommand{\appendixcontents}{%
  \section*{Appendix Contents}%
  \begingroup
  \small
  \@starttoc{atc}%
  \endgroup
}
\newcommand{\appendixsection}[1]{%
  \section{#1}%
  \addcontentsline{atc}{section}{\protect\numberline{\thesection}#1}%
}
\makeatother

\title{Linear? Representation? Hypothesis?}
\author{%
Benjamin Heinzerling\textsuperscript{\textnormal{1, 2}} \textnormal{and} Kentaro Inui\textsuperscript{\textnormal{3, 2, 1}} \\
\textsuperscript{\textnormal{1}}RIKEN \quad \textsuperscript{\textnormal{2}}Tohoku University \quad \textsuperscript{\textnormal{3}}MBZUAI \\
\hypersetup{urlcolor=black}\href{mailto:benjamin.heinzerling@riken.jp}{\tt benjamin.heinzerling@riken.jp} \hspace{0.06em} $\vert$ \hspace{0.12em} \href{mailto:kentaro.inui@mbzuai.ac.ae}{\tt kentaro.inui@mbzuai.ac.ae}%
}

\begin{document}
\maketitle

\begin{abstract}
Uses of the linear representation hypothesis (LRH) combine different, often implicit assumptions about what ``linear'' and ``representation'' mean, yielding hypotheses with distinct empirical claims.
Building on prior work, we develop a framework that organizes these claims into seven categories and defines assessment criteria for each.
Applying these criteria clarifies when studies invoking the LRH provide evidence for the same claim and when they address different questions.
The evidence broadly supports linear decodability, with more variable findings for geometry, transfer, and behavioral control.
We illustrate these distinctions through experiments on number representations, finding accurate decoding alongside limited transfer across prompts and unsuccessful interventions based on probe predictions.
Our framework can help contextualize existing findings and guide experiments that test explicit representational claims.
Since many of these distinctions are independent of linearity, we expect the framework to be useful beyond the LRH.\footnote{Code and data: \url{https://github.com/bheinzerling/linear-representation-hypothesis}}
\end{abstract}

\section{Introduction}

\begin{figure}[t]
\centering
\includegraphics[width=\columnwidth]{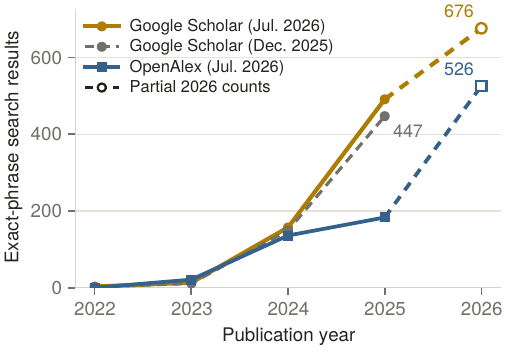}
\caption{Exact-phrase search counts for \emph{linear representation hypothesis} in scholarly indexes have risen sharply since 2023.
This growing uptake motivates clarifying the different empirical claims associated with the shared label.
Appendix~\ref{sec:lrh-search} gives retrieval details.}
\label{fig:lrh-mentions}
\end{figure}

In its arguably best-known formulation \citep{elhage2022toy}, the \emph{linear representation hypothesis} (\LRH{}) states that neural networks encode concepts along directions in activation space.
While formal and narrow versions have been proposed \citep{park2024linear,garg2026features}, the LRH label has seen rapid uptake (Figure~\ref{fig:lrh-mentions}) and now covers claims ranging from decodability, i.e., whether a linear probe predicts a target \citep{belinkov2022probing}, to causal claims about behavioral control and mediation \citep{tigges2023linear,arditi2024refusal,geiger2024finding}.
The LRH is routinely invoked to motivate and contextualize linear probing \citep[e.g.,][]{bereska2024mechanistic,jiao2024spin}, sparse autoencoders (SAEs) \citep[e.g.,][]{templeton2024scaling,makelov2024towards}, and activation steering \citep[e.g.,][]{scalena2024multi,wang2025semantics}.

The LRH label’s widening use raises questions about each term in its name.
What does \emph{linear} refer to? A direction or subspace in activation space, or a linear map used to decode information from activations?
What counts as a \emph{representation}? Decodable information, structure that preserves relations in the represented domain, or something the model uses in computation?
Do these meanings define the same hypothesis, or do they imply distinct claims that can be tested separately?

\begin{figure*}[t]
\centering
\input{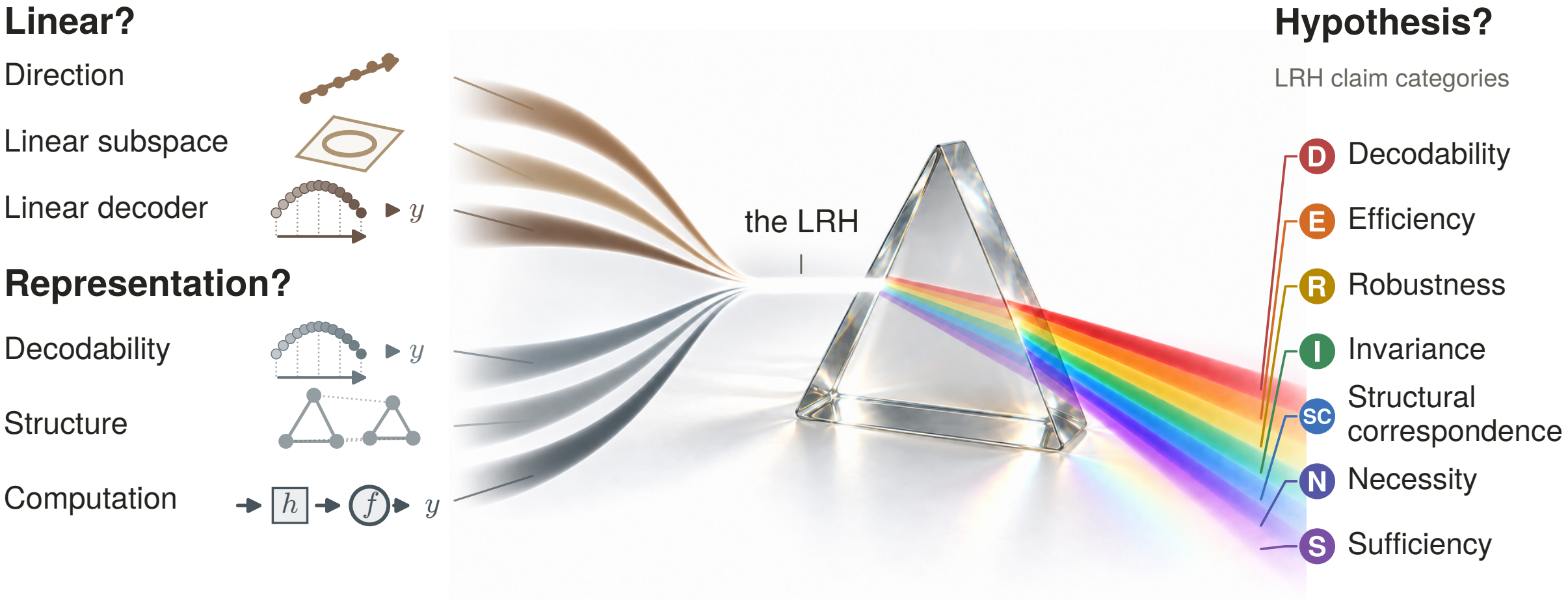}
\caption{The \LRH{} label combines different meanings of linearity and representation into hypotheses with distinct empirical claims.
Linearity can refer to a direction, subspace, or decoder; linear decoding is compatible with activations on a nonlinear manifold.
Representation can mean decodability, relational structure, or use in model computation.
The seven claims on the right concern different properties and may co-occur.}
\label{fig:claims}
\end{figure*}

Prior work has developed several distinctions.
\citet{harding2023operationalising} operationalizes information, use, and misrepresentation criteria for representation through probes and interventions on model activations.
\citet{costa2025flat} discuss linear decodability, algebraic manipulation of model behavior, and decomposition into feature mixtures.
\citet{garg2026features} distinguish linear representation from linear accessibility.
Finally, \citet{lee2026survey} formulate LRH claims for a model, representation location, feature, and evaluation distribution, and distinguish representation formation from use in computation.

Building on these accounts, we distinguish seven kinds of claim (Figure~\ref{fig:claims}) and assess evidence for each, enabling a more fine-grained account of representation in neural networks.
We define assessment criteria for these claims and compare evidence across studies, recording which claims are tested, what the results support, and under what experimental conditions.
For example, studies of truth directions in language models show strong decoding but mixed transfer, with necessity and mechanistic sufficiency untested (Table~\ref{tab:evidence-main}).
To illustrate these claims in a unified setting, we conduct experiments on number representations, finding gaps between accurate decoding, transfer across prompt variants, and behavioral control.
Numbers have known order and arithmetic relations, allowing us to assess representational geometry against criteria defined independently of probe performance.
We first define the seven claims (Section~\ref{sec:weak-strong}), then examine evidence for observational claims (Section~\ref{sec:weak-lrh}) and causal claims (Section~\ref{sec:empirical-evidence}).

\begin{table*}[t]
\centering
\fontsize{8.4}{9}\selectfont
\setlength{\tabcolsep}{\dimexpr1.2pt-(\textwidth-39.4mm-24pt)/820\relax}
\renewcommand{\arraystretch}{.98}
\begin{tabularx}{\textwidth}{@{}>{\centering\arraybackslash}m{7mm}>{\raggedright\arraybackslash}p{\dimexpr65mm+65mm/41\relax}>{\raggedright\arraybackslash}X*{6}{>{\centering\arraybackslash}m{3.9mm}}*{2}{>{\centering\arraybackslash}m{4.5mm}}@{}}
\toprule
\multirow{2}{7mm}{\textbf{Type}} & \multirow{2}{\dimexpr65mm+65mm/41\relax}{\textbf{Study and target}} & \multirow{2}{*}{\textbf{Candidate representation}} & \multicolumn{8}{c}{\textbf{Evidence by claim}} \\
\cmidrule(lr){4-11}
& & & \textbf{D} & \textbf{E} & \textbf{R} & \textbf{I} & \textbf{SC} & \textbf{N} & $\mathbf{S}_{\mathrm C}$ & $\mathbf{S}_{\mathrm M}$ \\
\midrule
\cellcolor{spectrumred!22}\textbf{D} & \citet{jobanputra2025subtract}: subtraction sign & Linear sign direction & \EvSupport{1} & \EvUntested & \EvUntested & \EvUntested & \EvUntested & \EvUntested & \EvUntested & \EvUntested \\
\cellcolor{spectrumred!22}\textbf{D} & \citet{kadlcik2025accurate}: number-token identity & Sinusoidal code; linear class scores & \EvSupport{3} & \EvUntested & \EvUntested & \EvUntested & \EvUntested & \EvUntested & \EvSupport{1} & \EvUntested \\
\cellcolor{spectrumorange!22}\textbf{E} & \citet{yao2026adaptivek}: text complexity & Linear complexity direction & \EvSupport{3} & \EvSupport{2} & \EvUntested & \EvUntested & \EvUntested & \EvUntested & \EvUntested & \EvUntested \\
\cellcolor{spectrumorange!22}\textbf{E} & \citet{fu2026convergent}: modular residues & Fourier spectra; modular directions & \EvMixed{3} & \EvSupport{2} & \EvUntested & \EvUntested & \EvSupport{1} & \EvUntested & \EvUntested & \EvUntested \\
\cellcolor{spectrumyellow!24}\textbf{R} & \citet{chanin2025absorption}: first-letter identity & Linear probes; SAE directions & \EvSupport{3} & \EvUntested & \EvAgainst{1} & \EvUntested & \EvUntested & \EvSupport{1} & \EvMixed{3} & \EvUntested \\
\cellcolor{spectrumyellow!24}\textbf{R} & \citet{paulo2026sparse}: SAE features & SAE encoder/decoder directions & \EvUntested & \EvUntested & \EvAgainst{3} & \EvUntested & \EvUntested & \EvUntested & \EvUntested & \EvUntested \\
\cellcolor{spectrumyellow!24}\textbf{R} & \citet{gerasimov2026unstable}: SAE decoder features & Decoder directions; shared subspaces & \EvUntested & \EvUntested & \EvMixed{3} & \EvUntested & \EvUntested & \EvSupport{1} & \EvUntested & \EvUntested \\
\cellcolor{spectrumgreen!22}\textbf{I} & \citet{gurnee2023language}: space and time & Space/time maps; selected neurons & \EvSupport{3} & \EvSupport{3} & \EvUntested & \EvSupport{2} & \EvUntested & \EvSupport{1} & \EvSupport{1} & \EvUntested \\
\cellcolor{spectrumgreen!22}\textbf{I} & \citet{marks2024geometry}: factual truth & Probe and mean-difference directions & \EvSupport{3} & \EvUntested & \EvUntested & \EvMixed{3} & \EvUntested & \EvUntested & \EvSupport{2} & \EvUntested \\
\cellcolor{spectrumgreen!22}\textbf{I} & \citet{bao2025probing}: factual truth & Linear truth-label probes & \EvSupport{3} & \EvSupport{2} & \EvUntested & \EvMixed{3} & \EvUntested & \EvUntested & \EvUntested & \EvUntested \\
\cellcolor{spectrumblue!22}\textbf{SC} & \citet{engels2025notall}: weekdays and months & Two-dimensional circular features & \EvUntested & \EvUntested & \EvSupport{1} & \EvSupport{1} & \EvSupport{3} & \EvUntested & \EvSupport{3} & \EvUntested \\
\cellcolor{spectrumblue!22}\textbf{SC} & \citet{hernandez2024linearity}: subject--object relations & Linear maps to object states & \EvMixed{3} & \EvSupport{2} & \EvUntested & \EvSupport{2} & \EvMixed{3} & \EvUntested & \EvSupport{2} & \EvUntested \\
\cellcolor{spectrumblue!22}\textbf{SC} & \citet{park2025geometry}: categorical and hierarchical concepts & Final-layer directions and polytopes & \EvUntested & \EvUntested & \EvSupport{1} & \EvUntested & \EvSupport{3} & \EvUntested & \EvSupport{1} & \EvUntested \\
\cellcolor{spectrumindigo!22}\textbf{N} & \citet{arditi2024refusal}: refusal & Selected mean-difference direction & \EvUntested & \EvUntested & \EvUntested & \EvUntested & \EvUntested & \EvSupport{3} & \EvSupport{3} & \EvSupport{1} \\
\cellcolor{spectrumindigo!22}\textbf{N} & \citet{tigges2023linear}: sentiment & Sentiment directions; traced circuits & \EvSupport{3} & \EvUntested & \EvSupport{3} & \EvMixed{2} & \EvSupport{1} & \EvSupport{3} & \EvSupport{3} & \EvSupport{1} \\
\cellcolor{spectrumviolet!22}\textbf{S} & \citet{levy2025base10}: decimal digits & Circular digit codes & \EvSupport{3} & \EvUntested & \EvUntested & \EvSupport{1} & \EvSupport{2} & \EvUntested & \EvSupport{1} & \EvUntested \\
\cellcolor{spectrumviolet!22}\textbf{S} & \citet{nanda2023emergent}: player-relative state & Linear square--state directions & \EvSupport{3} & \EvUntested & \EvUntested & \EvUntested & \EvUntested & \EvUntested & \EvSupport{3} & \EvSupport{1} \\
\cellcolor{spectrumviolet!22}\textbf{S} & \citet{kantamneni2025trigonometry}: integer arithmetic & Linear and periodic helix & \EvUntested & \EvUntested & \EvUntested & \EvSupport{1} & \EvSupport{3} & \EvSupport{2} & \EvSupport{3} & \EvSupport{2} \\
\cellcolor{spectrumviolet!22}\textbf{S} & \citet{makelov2023subspace}: factual recall and IOI & MLP and residual-stream directions & \EvSupport{1} & \EvUntested & \EvSupport{2} & \EvUntested & \EvUntested & \EvSupport{1} & \EvSupport{3} & \EvMixed{3} \\
\cellcolor{spectrumviolet!22}\textbf{S} & \citet{zhou2024fourier}: integer addition & Low/high-frequency Fourier components & \EvUntested & \EvUntested & \EvUntested & \EvUntested & \EvSupport{3} & \EvSupport{3} & \EvUntested & \EvSupport{2} \\
\bottomrule
\end{tabularx}
\caption{Evidence for the seven \LRH{} claims, with causal ($S_{\mathrm C}$) and mechanistic ($S_{\mathrm M}$) sufficiency rated separately.
Type marks the claim used to group each study; the evidence columns assess each claim separately.
D, E, R, I, SC, and N denote decodability, efficiency, robustness, invariance, structural correspondence, and necessity.
IOI denotes indirect-object identification.
Claim colors follow Figure~\ref{fig:claims}.
Markers indicate \protect\EvSupport{1}\,limited, \protect\EvSupport{2}\,moderate, or \protect\EvSupport{3}\,strong positive evidence; \protect\EvMixed{2}\,mixed evidence; \protect\EvAgainst{2}\,counterevidence; and \protect\EvUntested\,no reported test.
This excerpt covers 20 of the 30 studies in Appendix Table~\ref{tab:evidence-full}.}
\label{tab:evidence-main}
\end{table*}

\begin{figure*}[t]
\centering
\includegraphics[width=\textwidth]{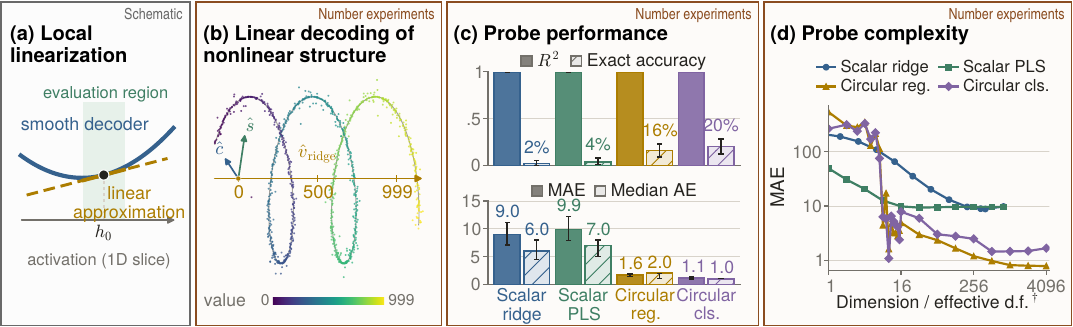}
\caption{Accurate probing is compatible with nonlinear activation structure.
(a) A smooth nonlinear decoder is approximately linear within a small evaluation region, allowing a linear probe to predict the target there.
(b) Ridge predictions and a sine--cosine pair from circular regression for 1,000 values (800 used for fitting).
The gray helix traces the target code.
(c) Probes on 100 test-value centroids of Llama-3.1-8B layer-10 addition-formula activations, averaged over 20 contexts.
Whiskers give 95\% test-value bootstrap intervals for fixed fits.
(d) Test MAE versus probe-specific dimension or effective degrees of freedom on the same activations and fixed value-disjoint split (log axes).
$\dagger$~The axis denotes ridge effective degrees of freedom, PLS component count, or circular-code dimension.
An MDL-based comparison \citep{voita2020information} gives a different ordering (Appendix~\ref{sec:probe-mdl}).
See Appendix Figure~\ref{fig:circular-components} for all ten circular components and Appendix~\ref{sec:numerical-probe-setup} for setup.}
\label{fig:decodability}
\end{figure*}

\begin{figure*}[t]
\centering
\includegraphics[width=\textwidth]{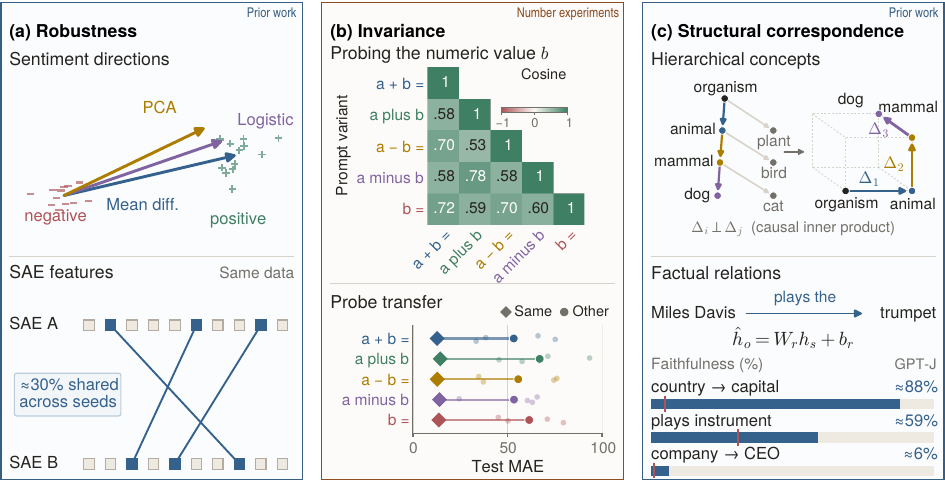}
\caption{Robustness and invariance have mixed support, with structural correspondence observed for specific semantic relations.
(a) Sentiment directions agree across methods \citep{tigges2023linear} (top); only about 30\% of SAE features are shared across seeds \citep{paulo2026sparse} (bottom).
(b) Numerical probe directions vary across prompt variants (top), and probes trained on one prompt variant have large errors when transferred to another variant (bottom).
Small circles show transfer errors for individual target variants; large circles show their mean, diamonds show within-variant error.
(c) Successive differences between concept vectors along a hierarchy are approximately orthogonal under the causal inner product \citep{park2025geometry} (top).
For factual relations, relation-specific linear maps predict object states $\hat h_o$ from subject states $h_s$, with varying faithfulness across relations \citep{hernandez2024linearity} (bottom).
Bars show first-token agreement with the full model; red marks show random-guess baselines.}
\label{fig:robustness-invariance-structure}
\end{figure*}

\begin{figure*}[t]
\centering
\includegraphics[width=\textwidth]{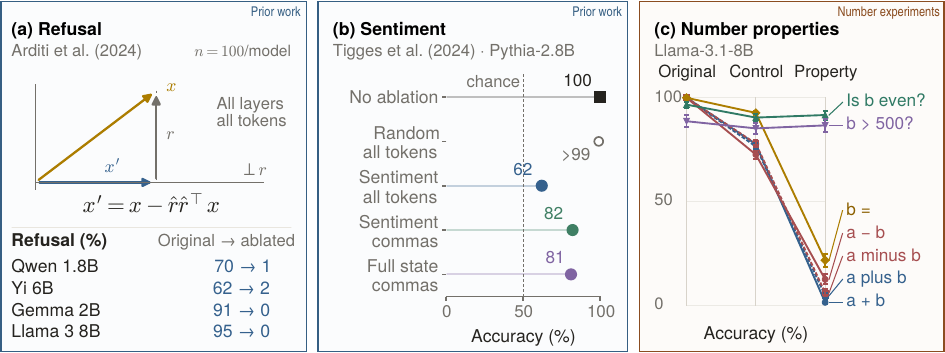}
\caption{Direction ablation and subspace deletion test causal necessity through changes in behavior.
(a) Removing an activation's component along the refusal direction suppresses refusal on harmful instructions in four models \citep{arditi2024refusal}.
(b) Ablating a sentiment direction lowers accuracy on originally correct Stanford Sentiment Treebank examples containing commas \citep{tigges2023linear}.
(c) Ablating a subspace fitted to number properties impairs arithmetic and copying more than parity and comparison.
\emph{Property} and \emph{Control} delete rank-41 spans fitted on addition formulas with true or shuffled property labels.
The contrast with \emph{Control} supports a behavioral role for the property subspace.
Whiskers give 95\% source-value-cluster bootstrap intervals, conditional on ten fitted bases.}
\label{fig:causal-use}
\end{figure*}

\begin{figure*}[t]
\centering
\includegraphics[width=\textwidth]{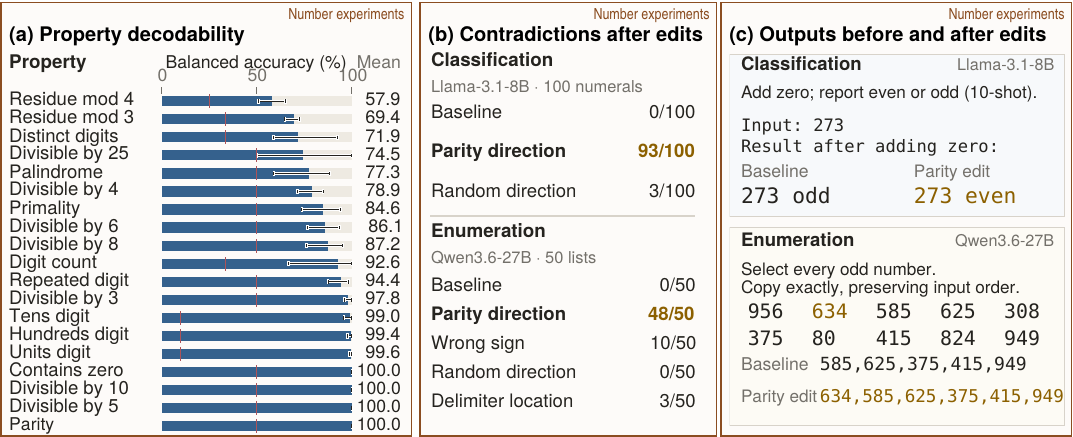}
\caption{Linear probes decode number properties, and parity-direction edits can induce contradictory outputs.
(a) Linear probes predict nineteen categorical properties from Llama-3.1-8B number-token activations in addition prompts.
Decoding is almost perfect for parity and individual decimal digits.
Bars show mean balanced accuracy for values held out from probe fitting.
Whiskers give min--max ranges across six to ten splits whose test sets contain every class; red ticks mark chance for each property.
(b) Contradictions after parity edits and controls on 100 classification queries (Llama-3.1-8B) and 50 enumeration lists (Qwen3.6-27B), all correct before editing.
(c) In classification, the edit flips the parity label while preserving the numeral; in enumeration, it adds an even numeral to an otherwise unchanged list of odd numerals.
See experimental setup in Appendix~\ref{sec:numerical-control-dimension}.}
\label{fig:number-property-accessibility-main}
\end{figure*}

\begin{figure*}[t]
\centering
\includegraphics[width=\textwidth]{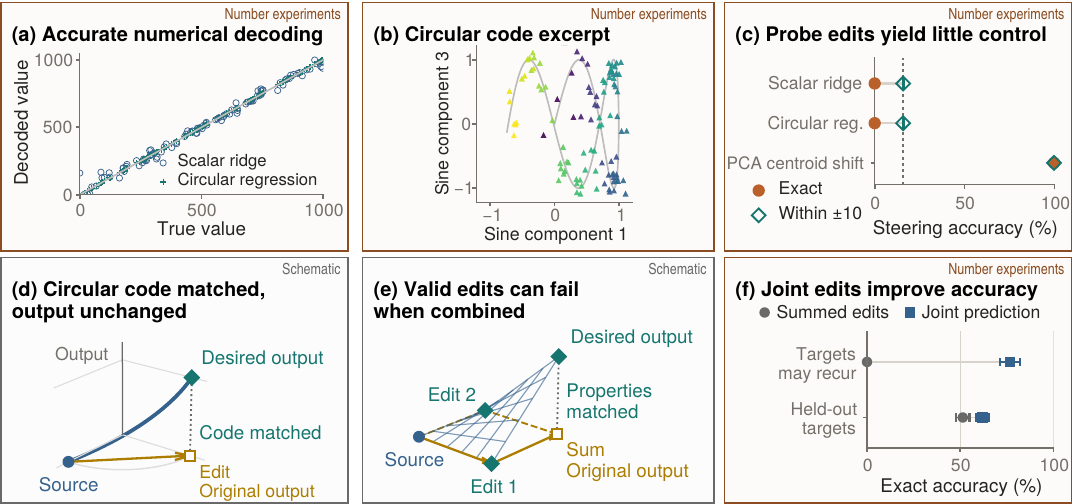}
\caption{Accurate decoding and a shared property subspace do not ensure successful control.
(a,b) Scalar and circular probes decode numbers from Llama-3.1-8B development prompts.
(c) Probe-derived edits of model activations do not yield the expected counterfactual model outputs, while centroid shifts using target activations achieve 99.8\% exact accuracy.
Gray curve in (b): target code; dotted line in (c): unedited accuracy within $\pm10$.
(d,e) Schematics illustrate how matching codes and combining individually valid edits can fail.
(f) Joint prediction yields more correct sums than adding edits predicted separately for each property.
Exact accuracy rises from 0\% to 77\% in the comparison in Section~\ref{sec:sufficiency} and from 51.4\% to 61.9\% at matched edit norms on held-out target values (Appendix~\ref{sec:held-out-target-edits}).
Whiskers give 95\% bootstrap intervals from resampling source prompts with all their target replacements and keeping the fits fixed.
Appendices~\ref{sec:numerical-probe-setup}--\ref{sec:numerical-control-dimension} describe how we fit the probes and construct the edits.}
\label{fig:numerical-sufficiency-atlas}
\end{figure*}

\section{A Spectrum of \LRH{} Claims}
\label{sec:weak-strong}

We distinguish seven kinds of claim about decodability, activation-space structure, and model computation (Figure~\ref{fig:claims}).
Each concerns a different property, and several can hold for the same representation.
This section describes the claims informally; Appendix~\ref{sec:claim-formalization} gives formal definitions.

\emph{Decodability} is tested by fitting a linear probe to model activations and evaluating its predictions on labeled, held-out examples.
This criterion underlies linear-probe analyses in computer vision and natural language processing \citep{alain2018understanding,liu2019linguistic,belinkov2022probing}.
\emph{Efficiency} adds a cost criterion, comparing probe complexity at comparable predictive performance \citep{gurnee2023language}, or complexity and fit jointly through measures such as description length \citep{voita2020information}.

Three further claims concern structures identified in model activations.
\emph{Robustness} requires directions or subspaces to agree across repetitions that vary the sampled examples, analysis choices, or model-training settings.
For example, sentiment directions and sparse-autoencoder features are favorable and unfavorable cases under this criterion \citep{tigges2023linear,paulo2026sparse}.
\emph{Invariance} requires a probe or the direction or subspace it identifies to transfer across target-preserving input variations, domains, or value ranges.
A test may assess frozen-probe accuracy, agreement between directions or subspaces identified separately in each setting, or both \citep{gurnee2023language,marks2024geometry,park2024linear}.
\emph{Structural correspondence} requires activation-space objects assigned to target values to preserve specified target relations, such as distances or operations \citep{shepard1970secondorder,kriegeskorte2008representational,shea2018structural}.
Representative findings are word vector algebra, circular representations, and categorical or hierarchical geometry \citep{mikolov2013linguistic,engels2025notall,park2025geometry}.

These first five categories concern observational claims about decodability and activation-space structure; the final two concern causal claims about model computation.
\emph{Necessity} requires that selectively removing information about the target property lowers task performance below a specified level \citep{elazar-etal-2021-amnesic,harding2023operationalising}.
We assess causal and mechanistic \emph{sufficiency} separately.
\emph{Causal sufficiency} tests whether editing activations to represent a target value produces the predicted behavior \citep{geiger-etal-2020-neural,harding2023operationalising}.
\emph{Mechanistic sufficiency} requires the hypothesized representation and transformations to explain ordinary computation and predict intervention effects, as in analyses of arithmetic \citep{zhou2024fourier,kantamneni2025trigonometry,feucht2026arithmetic}.
The connection to ordinary computation matters because interventions may result in computation that is ``unnatural'' for the model, e.g., by recruiting dormant pathways \citep{makelov2023subspace}.

Necessity and causal sufficiency provide complementary tests: redundant pathways can make information sufficient without making it necessary, and interacting components can make it necessary without making it sufficient \citep{heimersheim2024patching}.
The following sections examine what prior work and illustrative experiments establish for each LRH claim.

\section{Evidence for Observational Claims}
\label{sec:weak-lrh}

We now examine how prior work tests the five observational claims (Table~\ref{tab:evidence-main}) and conduct experiments with number representations, focusing on decoding performance, transfer across prompt variants, and activation-space structure.

\subsection{Decodability}
\label{sec:decodability}

Linear decodability has a broad evidence base in our review (Table~\ref{tab:evidence-main}, column D).
For example, linear probes predict geographic locations and dates from activations elicited by place names and event descriptions \citep{gurnee2023language}, distinguish representations of true and false statements \citep{marks2024geometry}, and decode board states from a model trained to predict Othello moves \citep{nanda2023emergent}.

However, accurate linear decoding is compatible with nonlinear activation-space structure.
A linear probe can locally approximate a smooth nonlinear decoder (Figure~\ref{fig:decodability}a).
For number representations, \citet{kantamneni2025trigonometry} fit a generalized helix whose linear magnitude component permits scalar decoding, and \citet{kadlcik2025accurate} improve number decoding accuracy with a circular classifier based on Fourier features.

\begingroup
\clubpenalty=10000
\textbf{Number experiments.} We compare these scalar and circular approaches as tests of the decodability claim, fitting two probes of each kind to the same Llama-3.1-8B activations.
Scalar probes predict numerical values directly, using ridge regression or partial least squares (PLS) \citep{wold2001pls,heinzerling2024monotonic}.
Our circular probes use sine--cosine encodings of those values, as in the classifier of \citet{kadlcik2025accurate}.
We average activations across addition prompts for each number and evaluate the probes on unseen values (Appendix~\ref{sec:numerical-probe-setup}).
All four attain $R^2>.99$, yet mean absolute error (MAE) is 1.1--1.6 for circular probes and 9.0--9.9 for scalar probes (Figure~\ref{fig:decodability}c).
That is, scalar probes already capture most of the variation in magnitude, but circular probes predict individual values more accurately.
Combining a scalar prediction with a predicted sine--cosine pair traces an approximate helix in the probe outputs (Figure~\ref{fig:decodability}b).
A plausible interpretation of these results is that scalar probes recover a linear magnitude component, while other activation components vary nonlinearly with numerical value.
More generally, this exemplifies how linear decodability places few constraints on representational geometry.
This geometric ambiguity offers one possible explanation for the decodability--control gap we encounter in Section~\ref{sec:sufficiency}: interventions based on probe predictions can leave behaviorally relevant components unchanged.
\par
\endgroup

\subsection{Efficiency}

The efficiency claim concerns the complexity needed to attain a given decoding accuracy.
Evidence for this claim includes linear probes that perform similarly to multilayer perceptrons when predicting locations and dates \citep{gurnee2023language} or survey response distributions \citep{jahanparast2026opinions}.
Minimum-description-length probing measures this trade-off by combining the costs of describing the probe and encoding the labels with it \citep{voita2020information}.

\textbf{Number experiments.} We examine this accuracy--complexity trade-off by varying regularization or dimensionality within each probe method from Section~\ref{sec:decodability}, using the same activations and value split (Figure~\ref{fig:decodability}d; six-model sweep in Appendix Figure~\ref{fig:probe-capacity-paths}).
At the smallest tested settings, scalar probes have lower error than circular probes.
With ten-dimensional codes, however, the circular probes become substantially more accurate.
On the helical interpretation, even a simple scalar probe can recover a linear representation of magnitude from position along the helix axis, while circular probes can distinguish individual integers more precisely once their codes have enough dimensions to capture the periodic structure.

\subsection{Robustness}
\label{sec:robustness}

Tests of robustness ask whether repeated analyses identify similar directions or subspaces.
For sentiment, \citet{tigges2023linear} find that mean differences, logistic regression, and principal component analysis identify similar directions (Figure~\ref{fig:robustness-invariance-structure}a, top).

Even with the method and data held fixed, individual feature directions can vary across runs.
\citet{paulo2026sparse} find that changing only the random initialization of a sparse autoencoder yields matching encoder and decoder directions for about 30\% of features (Figure~\ref{fig:robustness-invariance-structure}a, bottom).
Some agreement becomes apparent only when features are considered together.
\citet{gerasimov2026unstable} find that feature directions that vary across runs can still concentrate in similar subspaces.

\subsection{Invariance}

The invariance claim concerns whether a probe or activation-space structure transfers across contexts in which the same target property is expressed.
For example, \citet{bao2025probing} find that truth probes do not necessarily transfer from factual statements to question-answering tasks, and that probes trained on affirmative statements can fail on negated ones.

\textbf{Number experiments.} We test this invariance claim for numerical magnitude by keeping numerical values fixed across five prompt variants.
For each variant, we average activations over contexts for each number and fit a PLS magnitude probe.
We compare the fitted directions and test each probe unchanged on the other variants.
The mean cosine similarities between probe directions range from 0.53 to 0.78 across pairs of prompt variants, with each mean taken over six models and eleven relative layers (Figure~\ref{fig:robustness-invariance-structure}b, top).
Over the same models and layers, mean absolute error is about four times as high on other variants as on the training variant (Figure~\ref{fig:robustness-invariance-structure}b, bottom).
Aligning mean activations across variants using training data reduces this error, but a substantial gap persists (Appendix Figure~\ref{fig:prompt-family-pls-transfer}).
This transfer gap shows that decodability within a prompt variant does not by itself establish invariance across variants.

\subsection{Structural Correspondence}

Structural correspondence is tested by checking whether activation-space geometry or transformations preserve target relations.
For hierarchical concepts, \citet{park2025geometry} find that, under a suitable inner product, successive refinements such as animal\,$\to$\,mammal\,$\to$\,dog correspond to approximately orthogonal vector differences (Figure~\ref{fig:robustness-invariance-structure}c, top).
For factual relations, \citet{hernandez2024linearity} model the relationship between subjects and objects in activation space with relation-specific linear maps.
The map for \emph{plays instrument}, for example, takes a musician's representation to a state from which the model predicts which instrument they play (Figure~\ref{fig:robustness-invariance-structure}c, bottom).

How well these maps reproduce the model's predictions depends on the relation.
\citeauthor{hernandez2024linearity} find, for example, that even when the model answers correctly, agreement is much higher for musicians and their instruments than for companies and their CEOs (Figure~\ref{fig:robustness-invariance-structure}c, bottom).
\citet{merullo2025linear} link such differences across relations to the pretraining data, reporting better linear approximations for relations whose subject--object pairs occur together more often.

\section{Evidence for Causal Claims}
\label{sec:empirical-evidence}

The previous section examined decodability and activation-space structure; we now turn to causal necessity and sufficiency.

\subsection{Necessity}
\label{sec:necessity}

Necessity tests ask whether removing information about the target property disrupts the behavior it is thought to support \citep{harding2023operationalising}.\footnote{
Removal generally changes the distribution of activations, potentially producing off-distribution states \citep[Appendix~A]{mcgrath2023hydra}.
Behavioral changes can therefore reflect distribution shift as well as loss of target information.}
Removal methods include projecting out a probe direction and erasing linearly decodable information \citep{ravfogel2020null,belrose2023leace}.
For example, \citet{arditi2024refusal} suppress refusal on harmful instructions by ablating a refusal direction (Figure~\ref{fig:causal-use}a), and jointly removing additional directions can suppress refusal further \citep{wollschlager2025geometry}.
In a sentiment classification setting, \citet{tigges2023linear} find that ablating a sentiment direction lowers accuracy (Figure~\ref{fig:causal-use}b).

\textbf{Number experiments.} We use a similar comparison to test which numerical tasks depend on a subspace fitted to number properties.
Using Llama-3.1-8B activations from addition formulas, we fit the subspace to magnitude and nineteen categorical properties (Figure~\ref{fig:number-property-accessibility-main}a).
At the number token, we remove the component in this subspace or in a control subspace of the same dimension fitted to shuffled labels.
On addition formulas, accuracy falls from 100\% to 1.4\% after removing the property subspace, compared with 78\% after removing the control.
Removing the property subspace also disrupts subtraction and copying more than the control does.
For parity and magnitude comparison, the two deletions yield similar accuracies (Figure~\ref{fig:causal-use}c).

\subsection{Sufficiency}
\label{sec:sufficiency}

Causal sufficiency tests ask whether editing activations to represent a target value produces the predicted behavior.
The refusal direction from Section~\ref{sec:necessity} illustrates the distinction between necessity and sufficiency.
Removing it suppresses refusal on harmful instructions, and adding it can induce refusal on harmless instructions \citep{arditi2024refusal}.
Edits can indcue misrepresentations \citep{harding2023operationalising} or steer behavior \citep{li2023iti,tigges2023linear,zou2023representation}.
Importantly, how well a probe decodes a property is a poor guide to how strongly its direction will steer behavior. For example, truth probes with similar accuracy can yield different steering effects \citep{marks2024geometry}.
For numbers, sinusoidal embedding repair improves arithmetic \citep{kadlcik2025accurate}, yet edits from accurate circular digit probes succeed in only 10--15\% of copying trials \citep{levy2025base10}.
The pattern of errors after an edit can also provide evidence for mechanistic sufficiency.
In GPT-2 XL fine-tuned on addition, \citet{zhou2024fourier} find that low-frequency components of MLP outputs help estimate the magnitude of the sum.
As their account predicts, removing these components can shift the answer by tens while preserving the units digit.

\textbf{Number experiments.} We begin with parity, which a linear probe decodes almost perfectly from activations in addition prompts (Figure~\ref{fig:number-property-accessibility-main}a).
To test whether a parity edit can change the reported label while preserving the numeral, as in \texttt{273 odd} becoming \texttt{273 even}, we fit a direction to Llama-3.1-8B activations from parity questions.
Adding this direction to the activation at the query numeral produces such contradictions in 93 of 100 cases, versus 3 for a norm-matched random direction (Figure~\ref{fig:number-property-accessibility-main}b,c).
Parity directions fitted on addition formulas yield no such contradictions despite perfect decoding in that format. Some edits change the numeral while keeping its reported parity correct.

Changing a reported parity label is one form of control, but could be explained by the edit directly favoring an answer, in effect telling the model to, e.g., ``output \texttt{even}''. To evaluate parity control without relying on explicit output labels, we also test whether a parity edit changes which numerals Qwen3.6-27B selects from a list.
Adding a fitted parity direction at an even numeral makes Qwen include it in an otherwise correct list of odd numerals in 48 of 50 cases, more often than under any control edit (Figure~\ref{fig:number-property-accessibility-main}b,c and Appendix~\ref{sec:property-reasoning}).

The parity edits change how the model labels or selects a numeral. We next test whether editing an operand can change the sum the model computes.
In the prompt \texttt{92+9=}, we edit the activation at \texttt{9} so that probes predict the code for \texttt{10}.
If the model uses the edited activation as it would use the activation for \texttt{10}, its answer should change from \texttt{101} to \texttt{102}.
We refit scalar ridge and circular-regression probes on individual training prompts and use each fit for both decoding and steering.
The edits set each probe's prediction to the target code by construction (Appendix~\ref{sec:numerical-probe-geometry}), but the model produces no correct counterfactual sums with either edit.
Two controls use target activations at the same site.
For the first, namely centroid shift, we adapt the method of \citet{wurgaft2026manifold} and add the difference between target and source centroids in a 64-dimensional subspace.
For the other control, we replace the source activation with a matched target activation.
Both methods produce the intended sum in over 99\% of cases (Figure~\ref{fig:numerical-sufficiency-atlas}a--c).
Figure~\ref{fig:numerical-sufficiency-atlas}d illustrates how matching the target code can leave an output-relevant component unchanged.

The success of the centroid shifts motivates a test of the directions studied in Section~\ref{sec:necessity}.
Removing the 41-dimensional subspace fitted to twenty number properties disrupted addition.
Can edits within this subspace steer the model to a chosen sum?
Since the properties are linearly decodable (Figure~\ref{fig:number-property-accessibility-main}a), one might expect to steer addition by summing edits predicted separately from each property's source and target labels.
In the example above, this means not only editing along the magnitude direction from  \texttt{9} to  \texttt{10}, but adding edits to change represented parity from odd to even, number of digits from 1 to 2, divisibility by 5 and 10, as well as the edit vectors for all other relevant property changes.
However, the summed edits produce no correct counterfactual sums.
The schematic in Figure~\ref{fig:numerical-sufficiency-atlas}e illustrates how the summed edit can match target properties yet leave the output unchanged.
We therefore fit a linear predictor that uses the source activation and all source and target property labels together to estimate the shift toward a matched target activation.
On held-out source prompts, with target values allowed to recur across partitions, this joint predictor produces the intended sum in 77\% of cases (Figure~\ref{fig:numerical-sufficiency-atlas}f).
The subspace whose removal disrupted addition in \S\ref{sec:necessity} can thus also be used to steer the model to a chosen sum, with success depending on how the edit is constructed.

\section{Conclusions}

We have organized diverse invocations of the LRH into seven claims and defined criteria for assessing the evidence for each.
Comparing the evidence for these claims shows how studies interpret ``linear'' and ``representation'' differently and test distinct representational properties.
Experiments on number representations illustrate how these distinctions affect representational analysis.

Linear decodability has broad support in the reviewed literature, with more variable findings for geometry, transfer, and behavioral control.
In our number experiments, accurate decoding was compatible with nonlinear activation-space structure and coexisted with limited transfer across prompts.
Causal interventions yielded mixed results, with linear steering producing the intended outputs for some of the probed number properties.
Ablating a property subspace disrupted task performance.
Within that subspace, summing the edits predicted for individual properties yielded no correct counterfactual sums, but a joint linear predictor produced the intended sum in most cases.
These findings show why the different LRH claims should be assessed individually.

We hope that distinguishing these seven claims helps readers understand what findings in the LRH literature establish and recognize when studies address different questions.
For practitioners, the distinctions can clarify which aspects of linearity and representation an experiment tests and guide the choice of measurements and controls.
Many of these distinctions also apply to representations more generally, since decodability, structural correspondence, and use in computation pose separate empirical questions.
Examining how these properties relate within the same hypothesized representation could help build a cumulative account of representation in neural networks.

\section*{Limitations}

Our framework is likely incomplete.
For example, nonlinear interactions and composition of linear representations warrant future study.
Tests of individual directions or subspaces give only a partial account of how several representations combine during computation.
The conditions under which evidence for one claim supports another also need further analysis.

Applying the framework requires choosing a target property and candidate representation.
These choices can be difficult to justify for concepts whose content and relations are less precisely defined than those of numbers.
Assessments depend on the evaluation distribution and the criteria used to judge success (Appendix~\ref{sec:claim-formalization}).
Differences in these choices can limit comparisons across studies.

We prioritize cited studies with accessible full text, adding cases to cover all seven categories (Appendix~\ref{sec:evidence-comparison}).
We have not measured how often each claim is made or tested in the wider literature.
Evidence ratings require judging how directly tests bear on claims.
LLMs drafted initial ratings and summaries, which we checked against source papers; we then adjudicated the ratings with AI assistance.
Agreement among independent human coders was not measured.

Our experiments illustrate relationships among the claims for numerical properties in selected models and tasks.
How the transfer and control patterns generalize to other concepts is untested.
The helical interpretation is based on selected probe outputs, which leave the full activation-space geometry undetermined.
The control results apply to the tested probe fits, activation site, and edit rules.

The first comparison in Figure~\ref{fig:numerical-sufficiency-atlas}f varies predictor inputs, training targets, and edit norms together. It uses new source prompts and allows target values to recur across partitions.
In a separate experiment, we used the requested sum to select each edit (Appendix~\ref{sec:sum-guided-search}).
The model produced that sum in 99.4\% of cases with a 41-dimensional subspace fitted to number properties and in 89.7\% on average when we shuffled the property labels before fitting.
With the first 41 principal components of the training activations, the same search reached 99.8\% accuracy without using property labels to choose the subspace.

The bootstrap intervals reflect variation in evaluation examples with the probes or bases held fixed, so they exclude uncertainty across refits.
The transfer experiments also use a single split of numerical values, leaving sensitivity to other splits untested.

\bibliography{refs}

\begin{thebibliography}{74}
\providecommand{\natexlab}[1]{#1}

\bibitem[{Alain and Bengio(2018)}]{alain2018understanding}
Guillaume Alain and Yoshua Bengio. 2018.
\newblock \href {https://doi.org/10.48550/arXiv.1610.01644} {Understanding
  intermediate layers using linear classifier probes}.
\newblock \emph{Preprint}, arXiv:1610.01644.

\bibitem[{Ammar et~al.(2018)Ammar, Groeneveld, Bhagavatula, Beltagy, Crawford,
  Downey, Dunkelberger, Elgohary, Feldman, Ha, Kinney, Kohlmeier, Lo, Murray,
  Ooi, Peters, Power, Skjonsberg, Wang, Wilhelm, Yuan, van Zuylen, and
  Etzioni}]{ammar2018semantic}
Waleed Ammar, Dirk Groeneveld, Chandra Bhagavatula, Iz~Beltagy, Miles Crawford,
  Doug Downey, Jason Dunkelberger, Ahmed Elgohary, Sergey Feldman, Vu~Ha,
  Rodney Kinney, Sebastian Kohlmeier, Kyle Lo, Tyler Murray, Hsu-Han Ooi,
  Matthew Peters, Joanna Power, Sam Skjonsberg, Lucy~Lu Wang, and 4 others.
  2018.
\newblock \href {https://doi.org/10.18653/v1/N18-3011} {Construction of the
  literature graph in {Semantic Scholar}}.
\newblock In \emph{Proceedings of the 2018 Conference of the North American
  Chapter of the Association for Computational Linguistics: Human Language
  Technologies, Volume 3 (Industry Papers)}, pages 84--91. Association for
  Computational Linguistics.

\bibitem[{Arditi et~al.(2024)Arditi, Obeso, Syed, Paleka, Panickssery, Gurnee,
  and Nanda}]{arditi2024refusal}
Andy Arditi, Oscar Obeso, Aaquib Syed, Daniel Paleka, Nina Panickssery, Wes
  Gurnee, and Neel Nanda. 2024.
\newblock \href {https://doi.org/10.52202/079017-4322} {Refusal in language
  models is mediated by a single direction}.
\newblock In \emph{Advances in Neural Information Processing Systems},
  volume~37, pages 136037--136083. Curran Associates, Inc.

\bibitem[{Bao et~al.(2025)Bao, Zhang, Du, Zhao, Feng, Peng, and
  Yin}]{bao2025probing}
Yuntai Bao, Xuhong Zhang, Tianyu Du, Xinkui Zhao, Zhengwen Feng, Hao Peng, and
  Jianwei Yin. 2025.
\newblock \href {https://doi.org/10.18653/v1/2025.findings-acl.38} {Probing the
  geometry of truth: Consistency and generalization of truth directions in
  {LLMs} across logical transformations and question answering tasks}.
\newblock In \emph{Findings of the Association for Computational Linguistics:
  {ACL} 2025}, pages 682--700. Association for Computational Linguistics.

\bibitem[{Belinkov(2022)}]{belinkov2022probing}
Yonatan Belinkov. 2022.
\newblock \href {https://doi.org/10.1162/coli_a_00422} {Probing classifiers:
  Promises, shortcomings, and advances}.
\newblock \emph{Computational Linguistics}, 48(1):207--219.

\bibitem[{Belrose et~al.(2023)Belrose, Schneider-Joseph, Ravfogel, Cotterell,
  Raff, and Biderman}]{belrose2023leace}
Nora Belrose, David Schneider-Joseph, Shauli Ravfogel, Ryan Cotterell, Edward
  Raff, and Stella Biderman. 2023.
\newblock \href {https://doi.org/10.52202/075280-2884} {{LEACE}: Perfect linear
  concept erasure in closed form}.
\newblock In \emph{Advances in Neural Information Processing Systems},
  volume~36, pages 66044--66063. Curran Associates, Inc.

\bibitem[{Bereska and Gavves(2024)}]{bereska2024mechanistic}
Leonard Bereska and Stratis Gavves. 2024.
\newblock \href {https://openreview.net/forum?id=ePUVetPKu6} {Mechanistic
  interpretability for {AI} safety---a review}.
\newblock \emph{Transactions on Machine Learning Research}.

\bibitem[{Chanin et~al.(2025)Chanin, Wilken-Smith, Dulka, Bhatnagar, Golechha,
  and Bloom}]{chanin2025absorption}
David Chanin, James Wilken-Smith, Tom{\'a}{\v{s}} Dulka, Hardik Bhatnagar,
  Satvik Golechha, and Joseph Bloom. 2025.
\newblock \href {https://doi.org/10.52202/085713-2755} {A is for absorption:
  Studying feature splitting and absorption in sparse autoencoders}.
\newblock In \emph{Advances in Neural Information Processing Systems},
  volume~38, pages 82318--82355. Curran Associates, Inc.

\bibitem[{Costa et~al.(2025)Costa, Fel, Lubana, Tolooshams, and
  Ba}]{costa2025flat}
Val{\'e}rie Costa, Thomas Fel, Ekdeep~Singh Lubana, Bahareh Tolooshams, and
  Demba Ba. 2025.
\newblock \href {https://doi.org/10.52202/085713-1154} {From flat to
  hierarchical: Extracting sparse representations with matching pursuit}.
\newblock In \emph{Advances in Neural Information Processing Systems},
  volume~38, pages 34381--34424. Curran Associates, Inc.

\bibitem[{Csord{\'a}s et~al.(2024)Csord{\'a}s, Potts, Manning, and
  Geiger}]{csordas2024recurrent}
R{\'o}bert Csord{\'a}s, Christopher Potts, Christopher~D. Manning, and Atticus
  Geiger. 2024.
\newblock \href {https://doi.org/10.18653/v1/2024.blackboxnlp-1.17} {Recurrent
  neural networks learn to store and generate sequences using non-linear
  representations}.
\newblock In \emph{Proceedings of the 7th BlackboxNLP Workshop: Analyzing and
  Interpreting Neural Networks for NLP}, pages 248--262, Miami, Florida, US.
  Association for Computational Linguistics.

\bibitem[{Elazar et~al.(2021)Elazar, Ravfogel, Jacovi, and
  Goldberg}]{elazar-etal-2021-amnesic}
Yanai Elazar, Shauli Ravfogel, Alon Jacovi, and Yoav Goldberg. 2021.
\newblock \href {https://doi.org/10.1162/tacl_a_00359} {Amnesic probing:
  Behavioral explanation with amnesic counterfactuals}.
\newblock \emph{Transactions of the Association for Computational Linguistics},
  9:160--175.

\bibitem[{Elhage et~al.(2022)Elhage, Hume, Olsson, Schiefer, Henighan, Kravec,
  Hatfield-Dodds, Lasenby, Drain, Chen, Grosse, McCandlish, Kaplan, Amodei,
  Wattenberg, and Olah}]{elhage2022toy}
Nelson Elhage, Tristan Hume, Catherine Olsson, Nicholas Schiefer, Tom Henighan,
  Shauna Kravec, Zac Hatfield-Dodds, Robert Lasenby, Dawn Drain, Carol Chen,
  Roger Grosse, Sam McCandlish, Jared Kaplan, Dario Amodei, Martin Wattenberg,
  and Christopher Olah. 2022.
\newblock \href {https://doi.org/10.48550/arXiv.2209.10652} {Toy models of
  superposition}.
\newblock \emph{Preprint}, arXiv:2209.10652.

\bibitem[{Engels et~al.(2025)Engels, Michaud, Liao, Gurnee, and
  Tegmark}]{engels2025notall}
Joshua Engels, Eric~J. Michaud, Isaac Liao, Wes Gurnee, and Max Tegmark. 2025.
\newblock \href
  {https://proceedings.iclr.cc/paper_files/paper/2025/hash/d3221cdb27e49d9c1cd35ad254feccfe-Abstract-Conference.html}
  {Not all language model features are one-dimensionally linear}.
\newblock In \emph{International Conference on Learning Representations}, pages
  84591--84622.

\bibitem[{Feucht et~al.(2026)Feucht, Haklay, Bhalla, Wurgaft, Rager, Sarfati,
  Merullo, McGrath, Lewis, Lubana, Fel, and Geiger}]{feucht2026arithmetic}
Sheridan Feucht, Tal Haklay, Usha Bhalla, Daniel Wurgaft, Can Rager,
  Rapha{\"e}l Sarfati, Jack Merullo, Thomas McGrath, Owen Lewis, Ekdeep~Singh
  Lubana, Thomas Fel, and Atticus Geiger. 2026.
\newblock \href {https://doi.org/10.48550/arXiv.2605.01148} {Arithmetic in the
  wild: {Llama} uses base-10 addition to reason about cyclic concepts}.
\newblock \emph{Preprint}, arXiv:2605.01148.

\bibitem[{Fu et~al.(2026)Fu, Zhou, Belkin, Sharan, and Jia}]{fu2026convergent}
Deqing Fu, Tianyi Zhou, Mikhail Belkin, Vatsal Sharan, and Robin Jia. 2026.
\newblock \href
  {https://proceedings.colm.cc/paper_files/paper/2026/hash/7d6e43c0800b2465e4e3cb1012e6820e-Abstract-Conference.html}
  {Convergent evolution: How different language models learn similar number
  representations}.
\newblock In \emph{Third Conference on Language Modeling}.

\bibitem[{Garg et~al.(2026)Garg, Kleinberg, and Peng}]{garg2026features}
Nikhil Garg, Jon Kleinberg, and Kenny Peng. 2026.
\newblock \href {https://proceedings.mlr.press/v336/garg26a.html} {How many
  features can a language model store under the linear representation
  hypothesis?}
\newblock In \emph{Proceedings of the Thirty-Ninth Conference on Learning
  Theory}, volume 336 of \emph{Proceedings of Machine Learning Research}, pages
  5358--5376. PMLR.

\bibitem[{Geiger et~al.(2020)Geiger, Richardson, and
  Potts}]{geiger-etal-2020-neural}
Atticus Geiger, Kyle Richardson, and Christopher Potts. 2020.
\newblock \href {https://doi.org/10.18653/v1/2020.blackboxnlp-1.16} {Neural
  natural language inference models partially embed theories of lexical
  entailment and negation}.
\newblock In \emph{Proceedings of the Third {BlackboxNLP} Workshop on Analyzing
  and Interpreting Neural Networks for {NLP}}, pages 163--173. Association for
  Computational Linguistics.

\bibitem[{Geiger et~al.(2024)Geiger, Wu, Potts, Icard, and
  Goodman}]{geiger2024finding}
Atticus Geiger, Zhengxuan Wu, Christopher Potts, Thomas Icard, and Noah
  Goodman. 2024.
\newblock \href {https://proceedings.mlr.press/v236/geiger24a.html} {Finding
  alignments between interpretable causal variables and distributed neural
  representations}.
\newblock In \emph{Proceedings of the Third Conference on Causal Learning and
  Reasoning}, volume 236 of \emph{Proceedings of Machine Learning Research},
  pages 160--187. PMLR.

\bibitem[{Gerasimov et~al.(2026)Gerasimov, Rusalev, Balagansky, Laptev,
  Kurochkin, and Gavrilov}]{gerasimov2026unstable}
Gleb Gerasimov, Timofei Rusalev, Nikita Balagansky, Daniil Laptev, Vadim
  Kurochkin, and Daniil Gavrilov. 2026.
\newblock \href {https://doi.org/10.48550/arXiv.2606.12138} {Unstable features,
  reproducible subspaces: Understanding seed dependence in sparse
  autoencoders}.
\newblock \emph{Preprint}, arXiv:2606.12138.

\bibitem[{Grattafiori et~al.(2024)}]{grattafiori2024llama}
Aaron Grattafiori et~al. 2024.
\newblock \href {https://doi.org/10.48550/arXiv.2407.21783} {The {Llama} 3 herd
  of models}.
\newblock \emph{Preprint}, arXiv:2407.21783.

\bibitem[{Gurnee and Tegmark(2024)}]{gurnee2023language}
Wes Gurnee and Max Tegmark. 2024.
\newblock \href
  {https://proceedings.iclr.cc/paper_files/paper/2024/hash/0a6059857ae5c82ea9726ee9282a7145-Abstract-Conference.html}
  {Language models represent space and time}.
\newblock In \emph{International Conference on Learning Representations}, pages
  2483--2503.

\bibitem[{Harding(2023)}]{harding2023operationalising}
Jacqueline Harding. 2023.
\newblock \href {https://doi.org/10.1086/728685} {Operationalising
  representation in natural language processing}.
\newblock \emph{The British Journal for the Philosophy of Science}.

\bibitem[{Harris et~al.(2020)Harris, Millman, van~der Walt, Gommers, Virtanen,
  Cournapeau, Wieser, Taylor, Berg, Smith, Kern, Picus, Hoyer, van Kerkwijk,
  Brett, Haldane, del R{\'i}o, Wiebe, Peterson, G{\'e}rard-Marchant, Sheppard,
  Reddy, Weckesser, Abbasi, Gohlke, and Oliphant}]{harris2020numpy}
Charles~R. Harris, K.~Jarrod Millman, St{\'e}fan~J. van~der Walt, Ralf Gommers,
  Pauli Virtanen, David Cournapeau, Eric Wieser, Julian Taylor, Sebastian Berg,
  Nathaniel~J. Smith, Robert Kern, Matti Picus, Stephan Hoyer, Marten~H. van
  Kerkwijk, Matthew Brett, Allan Haldane, Jaime~Fern{\'a}ndez del R{\'i}o, Mark
  Wiebe, Pearu Peterson, and 7 others. 2020.
\newblock \href {https://doi.org/10.1038/s41586-020-2649-2} {Array programming
  with {NumPy}}.
\newblock \emph{Nature}, 585(7825):357--362.

\bibitem[{Heimersheim and Nanda(2024)}]{heimersheim2024patching}
Stefan Heimersheim and Neel Nanda. 2024.
\newblock \href {https://doi.org/10.48550/arXiv.2404.15255} {How to use and
  interpret activation patching}.
\newblock \emph{Preprint}, arXiv:2404.15255.

\bibitem[{Heinzerling and Inui(2024)}]{heinzerling2024monotonic}
Benjamin Heinzerling and Kentaro Inui. 2024.
\newblock \href {https://doi.org/10.18653/v1/2024.acl-short.18} {Monotonic
  representation of numeric attributes in language models}.
\newblock In \emph{Proceedings of the 62nd Annual Meeting of the Association
  for Computational Linguistics (Volume 2: Short Papers)}, pages 175--195,
  Bangkok, Thailand. Association for Computational Linguistics.

\bibitem[{Hernandez et~al.(2024)Hernandez, Sen~Sharma, Haklay, Meng,
  Wattenberg, Andreas, Belinkov, and Bau}]{hernandez2024linearity}
Evan Hernandez, Arnab Sen~Sharma, Tal Haklay, Kevin Meng, Martin Wattenberg,
  Jacob Andreas, Yonatan Belinkov, and David Bau. 2024.
\newblock \href
  {https://proceedings.iclr.cc/paper_files/paper/2024/hash/2b6d7285306fe896fca9b2e9a02ff6ec-Abstract-Conference.html}
  {Linearity of relation decoding in transformer language models}.
\newblock In \emph{International Conference on Learning Representations}, pages
  10504--10526.

\bibitem[{Hunter(2007)}]{hunter2007matplotlib}
John~D. Hunter. 2007.
\newblock \href {https://doi.org/10.1109/MCSE.2007.55} {{Matplotlib}: A {2D}
  graphics environment}.
\newblock \emph{Computing in Science \& Engineering}, 9(3):90--95.

\bibitem[{Jahanparast et~al.(2026)Jahanparast, Hong, and
  Chang}]{jahanparast2026opinions}
Erfan Jahanparast, Zhiqing Hong, and Serina Chang. 2026.
\newblock \href
  {https://proceedings.iclr.cc/paper_files/paper/2026/file/ebfd0d632e950922baad6ecb64cdc407-Paper-Conference.pdf}
  {What do large language models know about opinions?}
\newblock In \emph{International Conference on Learning Representations}, pages
  146105--146128.

\bibitem[{Jiao et~al.(2024)Jiao, Liu, Tang, Matter, Pfeffer, and
  Anderson}]{jiao2024spin}
Difan Jiao, Yilun Liu, Zhenwei Tang, Daniel Matter, J{\"u}rgen Pfeffer, and
  Ashton Anderson. 2024.
\newblock \href {https://doi.org/10.18653/v1/2024.findings-acl.277} {{SPIN}:
  Sparsifying and integrating internal neurons in large language models for
  text classification}.
\newblock In \emph{Findings of the Association for Computational Linguistics:
  {ACL} 2024}, pages 4666--4682. Association for Computational Linguistics.

\bibitem[{Jobanputra et~al.(2025)Jobanputra, Walter, Mehta, Veseli, Chapple,
  Wang, Chetani, Pavlick, Vergari, and Demberg}]{jobanputra2025subtract}
Mayank Jobanputra, Nils~Philipp Walter, Maitrey Mehta, Blerta Veseli, Evan
  Parker~Kelly Chapple, Yifan Wang, Sneha Chetani, Ellie Pavlick, Antonio
  Vergari, and Vera Demberg. 2025.
\newblock \href {https://doi.org/10.48550/arXiv.2511.02795} {Can {LLM}s
  subtract numbers?}
\newblock \emph{Preprint}, arXiv:2511.02795.

\bibitem[{Kadl{\v{c}}{\'i}k et~al.(2025)Kadl{\v{c}}{\'i}k, {\v{S}}tef{\'a}nik,
  Mickus, Kucha{\v{r}}, and Spiegel}]{kadlcik2025accurate}
Marek Kadl{\v{c}}{\'i}k, Michal {\v{S}}tef{\'a}nik, Timothee Mickus, Josef
  Kucha{\v{r}}, and Michal Spiegel. 2025.
\newblock \href {https://doi.org/10.18653/v1/2025.emnlp-main.1356} {Pre-trained
  language models learn remarkably accurate representations of numbers}.
\newblock In \emph{Proceedings of the 2025 Conference on Empirical Methods in
  Natural Language Processing}, pages 26705--26714, Suzhou, China. Association
  for Computational Linguistics.

\bibitem[{Kantamneni and Tegmark(2025)}]{kantamneni2025trigonometry}
Subhash Kantamneni and Max Tegmark. 2025.
\newblock \href {https://doi.org/10.48550/arXiv.2502.00873} {Language models
  use trigonometry to do addition}.
\newblock \emph{Preprint}, arXiv:2502.00873.

\bibitem[{Kriegeskorte et~al.(2008)Kriegeskorte, Mur, and
  Bandettini}]{kriegeskorte2008representational}
Nikolaus Kriegeskorte, Marieke Mur, and Peter~A. Bandettini. 2008.
\newblock \href {https://doi.org/10.3389/neuro.06.004.2008} {Representational
  similarity analysis---connecting the branches of systems neuroscience}.
\newblock \emph{Frontiers in Systems Neuroscience}, 2:4.

\bibitem[{Lee et~al.(2026{\natexlab{a}})Lee, Vi{\'e}gas, and
  Wattenberg}]{lee2026tensor}
Andrew Lee, Fernanda Vi{\'e}gas, and Martin Wattenberg. 2026{\natexlab{a}}.
\newblock \href {https://doi.org/10.48550/arXiv.2605.09967} {Tensor product
  representation probes reveal shared structure across linear directions}.
\newblock \emph{Preprint}, arXiv:2605.09967.

\bibitem[{Lee et~al.(2026{\natexlab{b}})Lee, Canby, Cho, and
  Hockenmaier}]{lee2026survey}
Sewoong Lee, Marc~E. Canby, Ikhyun Cho, and Julia Hockenmaier.
  2026{\natexlab{b}}.
\newblock \href {https://doi.org/10.18653/2026.blackboxnlp-1.48} {A survey on
  the linear representation hypothesis}.
\newblock In \emph{Proceedings of the 9th {B}lackbox{NLP} Workshop: Analyzing
  and Interpreting Neural Networks for {NLP}}, pages 835--851, Budapest,
  Hungary. Association for Computational Linguistics.

\bibitem[{Levy and Geva(2025)}]{levy2025base10}
Amit~Arnold Levy and Mor Geva. 2025.
\newblock \href {https://doi.org/10.18653/v1/2025.naacl-short.33} {Language
  models encode numbers using digit representations in base 10}.
\newblock In \emph{Proceedings of the 2025 Conference of the Nations of the
  Americas Chapter of the Association for Computational Linguistics: Human
  Language Technologies (Volume 2: Short Papers)}, pages 385--395, Albuquerque,
  New Mexico. Association for Computational Linguistics.

\bibitem[{Li et~al.(2023)Li, Patel, Vi{\'e}gas, Pfister, and
  Wattenberg}]{li2023iti}
Kenneth Li, Oam Patel, Fernanda Vi{\'e}gas, Hanspeter Pfister, and Martin
  Wattenberg. 2023.
\newblock \href {https://doi.org/10.52202/075280-1797} {Inference-time
  intervention: Eliciting truthful answers from a language model}.
\newblock In \emph{Advances in Neural Information Processing Systems},
  volume~36, pages 41451--41530. Curran Associates, Inc.

\bibitem[{Liu et~al.(2019)Liu, Gardner, Belinkov, Peters, and
  Smith}]{liu2019linguistic}
Nelson~F. Liu, Matt Gardner, Yonatan Belinkov, Matthew~E. Peters, and Noah~A.
  Smith. 2019.
\newblock \href {https://doi.org/10.18653/v1/N19-1112} {Linguistic knowledge
  and transferability of contextual representations}.
\newblock In \emph{Proceedings of the 2019 Conference of the North American
  Chapter of the Association for Computational Linguistics: Human Language
  Technologies, Volume 1 (Long and Short Papers)}, pages 1073--1094,
  Minneapolis, Minnesota. Association for Computational Linguistics.

\bibitem[{Makelov et~al.(2024)Makelov, Lange, Geiger, and
  Nanda}]{makelov2023subspace}
Aleksandar Makelov, Georg Lange, Atticus Geiger, and Neel Nanda. 2024.
\newblock \href
  {https://proceedings.iclr.cc/paper_files/paper/2024/hash/70b8505ac79e3e131756f793cd80eb8d-Abstract-Conference.html}
  {Is this the subspace you are looking for? an interpretability illusion for
  subspace activation patching}.
\newblock In \emph{International Conference on Learning Representations}, pages
  26486--26515.

\bibitem[{Makelov et~al.(2025)Makelov, Lange, and Nanda}]{makelov2024towards}
Aleksandar Makelov, Georg Lange, and Neel Nanda. 2025.
\newblock \href
  {https://proceedings.iclr.cc/paper_files/paper/2025/hash/53356aebeea8ffd40a8ac3bb66243162-Abstract-Conference.html}
  {Towards principled evaluations of sparse autoencoders for interpretability
  and control}.
\newblock In \emph{International Conference on Learning Representations}, pages
  33588--33636.

\bibitem[{Marks and Tegmark(2024)}]{marks2024geometry}
Samuel Marks and Max Tegmark. 2024.
\newblock \href
  {https://proceedings.colm.cc/paper_files/paper/2024/hash/32ebb6b560ee58abbdae834e5f37cb5d-Abstract-Conference.html}
  {The geometry of truth: Emergent linear structure in large language model
  representations of true/false datasets}.
\newblock In \emph{First Conference on Language Modeling}.

\bibitem[{Marshall et~al.(2025)Marshall, Scherlis, and
  Belrose}]{marshall2025refusal}
Thomas Marshall, Adam Scherlis, and Nora Belrose. 2025.
\newblock \href {https://doi.org/10.48550/arXiv.2411.09003} {Refusal in {LLM}s
  is an affine function}.
\newblock \emph{Preprint}, arXiv:2411.09003.

\bibitem[{McGrath et~al.(2023)McGrath, Rahtz, Kram{\'a}r, Mikulik, and
  Legg}]{mcgrath2023hydra}
Thomas McGrath, Matthew Rahtz, J{\'a}nos Kram{\'a}r, Vladimir Mikulik, and
  Shane Legg. 2023.
\newblock \href {https://doi.org/10.48550/arXiv.2307.15771} {The {Hydra}
  effect: Emergent self-repair in language model computations}.
\newblock \emph{Preprint}, arXiv:2307.15771.

\bibitem[{McKinney(2010)}]{mckinney2010pandas}
Wes McKinney. 2010.
\newblock \href {https://doi.org/10.25080/Majora-92bf1922-00a} {Data structures
  for statistical computing in {Python}}.
\newblock In \emph{Proceedings of the 9th Python in Science Conference}, pages
  56--61.

\bibitem[{Merullo et~al.(2025)Merullo, Smith, Wiegreffe, and
  Elazar}]{merullo2025linear}
Jack Merullo, Noah~A. Smith, Sarah Wiegreffe, and Yanai Elazar. 2025.
\newblock \href
  {https://proceedings.iclr.cc/paper_files/paper/2025/file/b35c6f99df526a798433fabff039bd50-Paper-Conference.pdf}
  {On linear representations and pretraining data frequency in language
  models}.
\newblock In \emph{International Conference on Learning Representations}, pages
  71963--71987.

\bibitem[{{Meta}(2024)}]{meta2024llama32}
{Meta}. 2024.
\newblock \href
  {https://ai.meta.com/blog/llama-3-2-connect-2024-vision-edge-mobile-devices/}
  {{Llama} 3.2: Revolutionizing edge {AI} and vision with open, customizable
  models}.

\bibitem[{Mikolov et~al.(2013)Mikolov, Yih, and Zweig}]{mikolov2013linguistic}
Tomas Mikolov, Wen-tau Yih, and Geoffrey Zweig. 2013.
\newblock \href {https://aclanthology.org/N13-1090/} {Linguistic regularities
  in continuous space word representations}.
\newblock In \emph{Proceedings of the 2013 Conference of the North American
  Chapter of the Association for Computational Linguistics: Human Language
  Technologies}, pages 746--751, Atlanta, Georgia. Association for
  Computational Linguistics.

\bibitem[{Nanda et~al.(2023)Nanda, Lee, and Wattenberg}]{nanda2023emergent}
Neel Nanda, Andrew Lee, and Martin Wattenberg. 2023.
\newblock \href {https://doi.org/10.18653/v1/2023.blackboxnlp-1.2} {Emergent
  linear representations in world models of self-supervised sequence models}.
\newblock In \emph{Proceedings of the 6th BlackboxNLP Workshop: Analyzing and
  Interpreting Neural Networks for NLP}, pages 16--30, Singapore. Association
  for Computational Linguistics.

\bibitem[{{OLMo Team}(2025)}]{teamolmo2025olmo2}
{OLMo Team}. 2025.
\newblock \href
  {https://proceedings.colm.cc/paper_files/paper/2025/hash/e68f3154ffebe9acddb8047cc197cb71-Abstract-Conference.html}
  {2 {OLMo} 2 furious ({COLM}'s version)}.
\newblock In \emph{Second Conference on Language Modeling}.

\bibitem[{{OpenAI}(2025)}]{openai2025gptoss}
{OpenAI}. 2025.
\newblock \href {https://deploymentsafety.openai.com/gpt-oss/architecture}
  {{gpt-oss-120b} \& {gpt-oss-20b} model card}.
\newblock OpenAI Deployment Safety Hub.

\bibitem[{Park et~al.(2025)Park, Choe, Jiang, and Veitch}]{park2025geometry}
Kiho Park, Yo~Joong Choe, Yibo Jiang, and Victor Veitch. 2025.
\newblock \href
  {https://proceedings.iclr.cc/paper_files/paper/2025/hash/be7430d22a4dae8516894e32f2fcc6db-Abstract-Conference.html}
  {The geometry of categorical and hierarchical concepts in large language
  models}.
\newblock In \emph{International Conference on Learning Representations}, pages
  76441--76463.

\bibitem[{Park et~al.(2024)Park, Choe, and Veitch}]{park2024linear}
Kiho Park, Yo~Joong Choe, and Victor Veitch. 2024.
\newblock \href {https://proceedings.mlr.press/v235/park24c.html} {The linear
  representation hypothesis and the geometry of large language models}.
\newblock In \emph{Proceedings of the 41st International Conference on Machine
  Learning}, volume 235 of \emph{Proceedings of Machine Learning Research},
  pages 39643--39666. PMLR.

\bibitem[{Paszke et~al.(2019)Paszke, Gross, Massa, Lerer, Bradbury, Chanan,
  Killeen, Lin, Gimelshein, Antiga, Desmaison, Kopf, Yang, DeVito, Raison,
  Tejani, Chilamkurthy, Steiner, Fang, Bai, and Chintala}]{paszke2019pytorch}
Adam Paszke, Sam Gross, Francisco Massa, Adam Lerer, James Bradbury, Gregory
  Chanan, Trevor Killeen, Zeming Lin, Natalia Gimelshein, Luca Antiga, Alban
  Desmaison, Andreas Kopf, Edward Yang, Zachary DeVito, Martin Raison, Alykhan
  Tejani, Sasank Chilamkurthy, Benoit Steiner, Lu~Fang, and 2 others. 2019.
\newblock \href
  {https://papers.nips.cc/paper_files/paper/2019/hash/bdbca288fee7f92f2bfa9f7012727740-Abstract.html}
  {{PyTorch}: An imperative style, high-performance deep learning library}.
\newblock In \emph{Advances in Neural Information Processing Systems},
  volume~32.

\bibitem[{Paulo and Belrose(2026)}]{paulo2026sparse}
Gon{\c c}alo Paulo and Nora Belrose. 2026.
\newblock \href
  {https://proceedings.iclr.cc/paper_files/paper/2026/file/3c1fe56b043848b211030c202764c6a7-Paper-Conference.pdf}
  {Sparse autoencoders trained on the same data learn different features}.
\newblock In \emph{International Conference on Learning Representations}, pages
  35748--35760.

\bibitem[{Pedregosa et~al.(2011)Pedregosa, Varoquaux, Gramfort, Michel,
  Thirion, Grisel, Blondel, Prettenhofer, Weiss, Dubourg, Vanderplas, Passos,
  Cournapeau, Brucher, Perrot, and Duchesnay}]{pedregosa2011scikit}
Fabian Pedregosa, Ga{\"e}l Varoquaux, Alexandre Gramfort, Vincent Michel,
  Bertrand Thirion, Olivier Grisel, Mathieu Blondel, Peter Prettenhofer, Ron
  Weiss, Vincent Dubourg, Jake Vanderplas, Alexandre Passos, David Cournapeau,
  Matthieu Brucher, Matthieu Perrot, and {\'E}douard Duchesnay. 2011.
\newblock \href {https://www.jmlr.org/papers/v12/pedregosa11a.html}
  {Scikit-learn: Machine learning in {Python}}.
\newblock \emph{Journal of Machine Learning Research}, 12(85):2825--2830.

\bibitem[{{Qwen Team}(2026)}]{qwen2026qwen36}
{Qwen Team}. 2026.
\newblock \href {https://huggingface.co/Qwen/Qwen3.6-27B} {{Qwen3.6-27B} model
  card}.
\newblock Hugging Face model repository.

\bibitem[{Ravfogel et~al.(2020)Ravfogel, Elazar, Gonen, Twiton, and
  Goldberg}]{ravfogel2020null}
Shauli Ravfogel, Yanai Elazar, Hila Gonen, Michael Twiton, and Yoav Goldberg.
  2020.
\newblock \href {https://doi.org/10.18653/v1/2020.acl-main.647} {Null it out:
  Guarding protected attributes by iterative nullspace projection}.
\newblock In \emph{Proceedings of the 58th Annual Meeting of the Association
  for Computational Linguistics}, pages 7237--7256. Association for
  Computational Linguistics.

\bibitem[{Sakata et~al.(2026)Sakata, Heinzerling, Ito, Yokoi, and
  Inui}]{sakata2026hierarchy}
Masaki Sakata, Benjamin Heinzerling, Takumi Ito, Sho Yokoi, and Kentaro Inui.
  2026.
\newblock \href {https://doi.org/10.48550/arXiv.2604.07886} {Linear
  representations of hierarchical concepts in language models}.
\newblock \emph{Preprint}, arXiv:2604.07886.

\bibitem[{Scalena et~al.(2024)Scalena, Sarti, and Nissim}]{scalena2024multi}
Daniel Scalena, Gabriele Sarti, and Malvina Nissim. 2024.
\newblock \href {https://doi.org/10.18653/v1/2024.blackboxnlp-1.34}
  {Multi-property steering of large language models with dynamic activation
  composition}.
\newblock In \emph{Proceedings of the 7th {BlackboxNLP} Workshop: Analyzing and
  Interpreting Neural Networks for {NLP}}, pages 577--603. Association for
  Computational Linguistics.

\bibitem[{Shea(2018)}]{shea2018structural}
Nicholas Shea. 2018.
\newblock \href {https://doi.org/10.1093/oso/9780198812883.003.0005}
  {Structural correspondence}.
\newblock In \emph{Representation in Cognitive Science}, pages 111--144. Oxford
  University Press.

\bibitem[{Shepard and Chipman(1970)}]{shepard1970secondorder}
Roger~N. Shepard and Susan Chipman. 1970.
\newblock \href {https://doi.org/10.1016/0010-0285(70)90002-2} {Second-order
  isomorphism of internal representations: Shapes of states}.
\newblock \emph{Cognitive Psychology}, 1(1):1--17.

\bibitem[{{Team OLMo}(2026)}]{teamolmo2026olmo3}
{Team OLMo}. 2026.
\newblock \href {https://doi.org/10.48550/arXiv.2512.13961} {{OLMo} 3}.
\newblock \emph{Preprint}, arXiv:2512.13961.

\bibitem[{Templeton et~al.(2024)Templeton, Conerly, Marcus, Lindsey, Bricken,
  Chen, Pearce, Citro, Ameisen, Jones, Cunningham, Turner, McDougall,
  MacDiarmid, Tamkin, Durmus, Hume, Mosconi, Freeman, Sumers, Rees, Batson,
  Jermyn, Carter, Olah, and Henighan}]{templeton2024scaling}
Adly Templeton, Tom Conerly, Jonathan Marcus, Jack Lindsey, Trenton Bricken,
  Brian Chen, Adam Pearce, Craig Citro, Emmanuel Ameisen, Andy Jones, Hoagy
  Cunningham, Nicholas~L. Turner, Callum McDougall, Monte MacDiarmid, Alex
  Tamkin, Esin Durmus, Tristan Hume, Francesco Mosconi, C.~Daniel Freeman, and
  7 others. 2024.
\newblock \href
  {https://transformer-circuits.pub/2024/scaling-monosemanticity/index.html}
  {Scaling monosemanticity: Extracting interpretable features from {Claude 3
  Sonnet}}.
\newblock Transformer Circuits Thread.

\bibitem[{Tigges et~al.(2024)Tigges, Hollinsworth, Geiger, and
  Nanda}]{tigges2023linear}
Curt Tigges, Oskar~J. Hollinsworth, Atticus Geiger, and Neel Nanda. 2024.
\newblock \href {https://doi.org/10.18653/v1/2024.blackboxnlp-1.5} {Language
  models linearly represent sentiment}.
\newblock In \emph{Proceedings of the 7th BlackboxNLP Workshop: Analyzing and
  Interpreting Neural Networks for NLP}, pages 58--87, Miami, Florida, US.
  Association for Computational Linguistics.

\bibitem[{Virtanen et~al.(2020)Virtanen, Gommers, Oliphant
  et~al.}]{virtanen2020scipy}
Pauli Virtanen, Ralf Gommers, Travis~E. Oliphant, et~al. 2020.
\newblock \href {https://doi.org/10.1038/s41592-019-0686-2} {{SciPy} 1.0:
  Fundamental algorithms for scientific computing in {Python}}.
\newblock \emph{Nature Methods}, 17(3):261--272.

\bibitem[{Voita and Titov(2020)}]{voita2020information}
Elena Voita and Ivan Titov. 2020.
\newblock \href {https://doi.org/10.18653/v1/2020.emnlp-main.14}
  {Information-theoretic probing with minimum description length}.
\newblock In \emph{Proceedings of the 2020 Conference on Empirical Methods in
  Natural Language Processing (EMNLP)}, pages 183--196, Online. Association for
  Computational Linguistics.

\bibitem[{Wang et~al.(2025)Wang, Yang, and Peng}]{wang2025semantics}
Weixuan Wang, Jingyuan Yang, and Wei Peng. 2025.
\newblock \href
  {https://proceedings.iclr.cc/paper_files/paper/2025/hash/c4d26a95fd83f8e590f81c54ae670b5d-Abstract-Conference.html}
  {Semantics-adaptive activation intervention for {LLMs} via dynamic steering
  vectors}.
\newblock In \emph{International Conference on Learning Representations}, pages
  79334--79351.

\bibitem[{Wold et~al.(2001)Wold, Sj{\"o}str{\"o}m, and Eriksson}]{wold2001pls}
Svante Wold, Michael Sj{\"o}str{\"o}m, and Lennart Eriksson. 2001.
\newblock \href {https://doi.org/10.1016/S0169-7439(01)00155-1}
  {{PLS}-regression: A basic tool of chemometrics}.
\newblock \emph{Chemometrics and Intelligent Laboratory Systems},
  58(2):109--130.

\bibitem[{Wolf et~al.(2020)Wolf, Debut, Sanh, Chaumond, Delangue, Moi, Cistac,
  Rault, Louf, Funtowicz, Davison, Shleifer, von Platen, Ma, Jernite, Plu, Xu,
  Le~Scao, Gugger, Drame, Lhoest, and Rush}]{wolf2020transformers}
Thomas Wolf, Lysandre Debut, Victor Sanh, Julien Chaumond, Clement Delangue,
  Anthony Moi, Pierric Cistac, Tim Rault, Remi Louf, Morgan Funtowicz, Joe
  Davison, Sam Shleifer, Patrick von Platen, Clara Ma, Yacine Jernite, Julien
  Plu, Canwen Xu, Teven Le~Scao, Sylvain Gugger, and 3 others. 2020.
\newblock \href {https://doi.org/10.18653/v1/2020.emnlp-demos.6} {Transformers:
  State-of-the-art natural language processing}.
\newblock In \emph{Proceedings of the 2020 Conference on Empirical Methods in
  Natural Language Processing: System Demonstrations}, pages 38--45.
  Association for Computational Linguistics.

\bibitem[{Wollschl{\"a}ger et~al.(2025)Wollschl{\"a}ger, Elstner, Geisler,
  Cohen-Addad, G{\"u}nnemann, and Gasteiger}]{wollschlager2025geometry}
Tom Wollschl{\"a}ger, Jannes Elstner, Simon Geisler, Vincent Cohen-Addad,
  Stephan G{\"u}nnemann, and Johannes Gasteiger. 2025.
\newblock \href {https://proceedings.mlr.press/v267/wollschlager25a.html} {The
  geometry of refusal in large language models: Concept cones and
  representational independence}.
\newblock In \emph{Proceedings of the 42nd International Conference on Machine
  Learning}, volume 267 of \emph{Proceedings of Machine Learning Research},
  pages 66945--66970. PMLR.

\bibitem[{Wurgaft et~al.(2026)Wurgaft, Rager, Kowal, Shyam, Feucht, Bhalla,
  Haklay, Bigelow, Sarfati, McGrath, Lewis, Merullo, Goodman, Fel, Geiger, and
  Lubana}]{wurgaft2026manifold}
Daniel Wurgaft, Can Rager, Matthew Kowal, Vasudev Shyam, Sheridan Feucht, Usha
  Bhalla, Tal Haklay, Eric Bigelow, Raphael Sarfati, Thomas McGrath, Owen
  Lewis, Jack Merullo, Noah Goodman, Thomas Fel, Atticus Geiger, and
  Ekdeep~Singh Lubana. 2026.
\newblock \href {https://doi.org/10.48550/arXiv.2605.05115} {Manifold steering
  reveals the shared geometry of neural network representation and behavior}.
\newblock \emph{Preprint}, arXiv:2605.05115.

\bibitem[{Yao et~al.(2026)Yao, Zhang, and Du}]{yao2026adaptivek}
Yifei Yao, Hanrong Zhang, and Mengnan Du. 2026.
\newblock \href {https://doi.org/10.18653/v1/2026.findings-acl.1187}
  {{AdaptiveK}: Complexity-driven sparse autoencoders for interpretable
  language model representations}.
\newblock In \emph{Findings of the Association for Computational Linguistics:
  {ACL} 2026}, pages 23702--23728. Association for Computational Linguistics.

\bibitem[{Zhou et~al.(2024)Zhou, Fu, Sharan, and Jia}]{zhou2024fourier}
Tianyi Zhou, Deqing Fu, Vatsal Sharan, and Robin Jia. 2024.
\newblock \href {https://doi.org/10.52202/079017-0792} {Pre-trained large
  language models use {Fourier} features to compute addition}.
\newblock In \emph{Advances in Neural Information Processing Systems},
  volume~37, pages 25120--25151. Curran Associates, Inc.

\bibitem[{Zou et~al.(2023)Zou, Phan, Chen, Campbell, Guo, Ren, Pan, Yin,
  Mazeika, Dombrowski, Goel, Li, Byun, Wang, Mallen, Basart, Koyejo, Song,
  Fredrikson, Kolter, and Hendrycks}]{zou2023representation}
Andy Zou, Long Phan, Sarah Chen, James Campbell, Phillip Guo, Richard Ren,
  Alexander Pan, Xuwang Yin, Mantas Mazeika, Ann-Kathrin Dombrowski, Shashwat
  Goel, Nathaniel Li, Michael~J. Byun, Zifan Wang, Alex Mallen, Steven Basart,
  Sanmi Koyejo, Dawn Song, Matt Fredrikson, and 2 others. 2023.
\newblock \href {https://doi.org/10.48550/arXiv.2310.01405} {Representation
  engineering: A top-down approach to {AI} transparency}.
\newblock \emph{Preprint}, arXiv:2310.01405.

\end{thebibliography}

\clearpage
\appendix
\raggedbottom
\appendixcontents

\renewcommand{\dbltopfraction}{.95}
\renewcommand{\textfraction}{.02}

\appendixsection{Search Procedure for Figure~\ref{fig:lrh-mentions}}
\label{sec:lrh-search}

Figure~\ref{fig:lrh-mentions} plots annual search-result counts for the phrase \emph{``linear representation hypothesis''}.
The gray series shows the December 2025 Google Scholar estimates from Table~1 of \citet{lee2026survey}.
A separate table records the ochre Google Scholar estimates and the blue OpenAlex counts for 31 July 2026.
Open markers indicate partial 2026 counts.
The \href{https://github.com/bheinzerling/linear-representation-hypothesis/blob/paper-2026-11-16-provenance/data/mentions/retrieval_ledger.json}{retrieval ledger} links the dated table and the recorded query URLs.
The OpenAlex URL specifies \texttt{search.exact} and grouping by publication year, with no subject-area filter.
We interpret changes in counts within each series because the retrieval procedures differ.
The original July responses, page captures, exact access times, and Google Scholar year-filter parameters are unavailable.
Verification of the July series is therefore limited to the stored counts.

We used a separate OpenAlex search restricted to computer science to construct the corpus described in Appendix~\ref{sec:evidence-comparison}.
We retained 206 PDFs from candidates with at least one Semantic Scholar citation and a phrase match in the text identified as the main body by section-heading rules.
These rules can include reference entries in the extracted main body.
We excluded matches flagged as titles, running headers, or table-of-contents entries.
We extracted the paragraphs containing each retained match and one on each side where available.
Merging overlapping passages yielded 376 \emph{episodes}.

An episode was substantive if it stated or attributed an LRH proposition, used it as a premise, or assessed or qualified it.
We classified the episodes using two separate sessions of \texttt{gpt-5.6-sol} with high reasoning effort.
Both sessions coded 38 episodes in a pilot study to test the coding instructions.
Over two coding rounds, we divided the remaining 338 episodes evenly between the sessions for primary annotation.
In each round, both sessions coded the same 30 episodes to assess agreement.
The corpus counts use one label per episode, either the assigned session's label or the label retained after pilot adjudication.
In 19 of the 206 PDFs, those annotations classified every episode as bibliography-only.
We merged three verified preprint--proceedings pairs.
Of the resulting 203 papers, 182 (90\%) had at least one substantive episode.
Estimating prevalence among the results in Figure~\ref{fig:lrh-mentions} would require representative sampling from those searches.

An author reviewed the agreement sample of 60 episodes from 54 documents.
We began coding with 100 documents and added 106 for the second round.
We sampled ten episodes at random per citation-rank group.
The first draw used Semantic Scholar ranks 1--34, 35--67, and 68--100, excluding 38 pilot episodes and 46 others at ranks 101--141.
For the second draw, we split the new documents into thirds by rank.
The author used an interface that linked to the PDFs and hid the model's labels, citation ranks, and sampling groups.
The audit involved no recruited participants or crowdworkers and collected no participant data.

Both sessions returned identical status labels for all 60 episodes and agreed with the author's status judgment in 58 cases.
In the two disagreements, the author classified one episode as a structural fragment and the other as substantive.
Both sessions labeled the first substantive and the second unclear.
The model can make the same error in both sessions.
Table~\ref{tab:lrh-substantive-annotations} summarizes the audit and corpus classifications.
The \href{https://github.com/bheinzerling/linear-representation-hypothesis/tree/main/data/literature/human_audit}{released audit records} include case-level status and purpose judgments, episode identifiers, sampling phases, and a script to reproduce the audit counts and agreement statistics.

\begin{table}[H]
\centering
\small
\setlength{\tabcolsep}{3pt}
\begin{tabular}{@{}lrrrr@{}}
\toprule
Annotation & $n$ & Substantive & Non-subst. & Unclear \\
\midrule
Human & 60 & 47 (78\%) & 13 & 0 \\
LLM (audit) & 60 & 47 (78\%) & 12 & 1 \\
LLM (corpus) & 376 & 314 (84\%) & 56 & 6 \\
\bottomrule
\end{tabular}
\caption{Episode-status counts for the audit sample and full corpus.
The first two rows cover the same 60 episodes, all included in the corpus row.
Both sessions returned identical status labels on the audit sample.
In non-substantive episodes, the phrase occurs only in reference entries or structural fragments.
Unclear cases provide insufficient context.}
\label{tab:lrh-substantive-annotations}
\end{table}

\clearpage
\onecolumn
\appendixsection{Formal Claim Definitions}
\label{sec:claim-formalization}

Table~\ref{tab:claim-criteria} formalizes the seven claims in Section~\ref{sec:weak-strong}.
Each claim specifies what is linear (e.g., a direction, subspace, or score map), the evaluation distribution $D$, measure, and threshold.
For input $x$, a linear probe $a$ applies an affine map to the activation $h(x)$ at a specified site.
A rule specified before fitting converts the resulting scores or code to the prediction $\widehat C_a(x)$.
For target value $C(x)$ and error measure $e$, estimate the expected probe error $L_D(a)=\E_{x\sim D}[e(\widehat C_a(x),C(x))]$ on examples held out from probe fitting and selection.
We use $\epsilon$ to bound error and $\approx$ when measured agreement meets the threshold.
\begin{table}[H]
\centering
\small
\setlength{\tabcolsep}{5pt}
\renewcommand{\arraystretch}{1.00}
\begin{tabularx}{\textwidth}{@{}>{\raggedright\arraybackslash}p{22mm}>{\raggedright\arraybackslash}p{48mm}>{\raggedright\arraybackslash}X@{}}
\toprule
\textbf{Claim} & \textbf{Informal statement} & \textbf{Formal criterion and test conditions} \\
\midrule
Decodability & A linear probe fitted to model activations predicts a target on held-out examples.
& $\displaystyle L_D(a)\leq\epsilon$. \\
\addlinespace[1.5pt]
Efficiency & A linear probe has lower complexity or uses fewer labels at comparable predictive performance, or has a shorter total description length.
& Compare with non-linear probe $b$ on the same distribution $D$, using a cost $K$ that measures complexity or counts training labels.
\par $\displaystyle L_D(a)\leq L_D(b)+\delta,\qquad K(a)<K(b)$.
\par Here $\delta\geq0$ allows an increase in error.
For description length, require $K_{\mathrm{code}}(a)<K_{\mathrm{code}}(b)$, where $K_{\mathrm{code}}$ is the total bits to encode the same labels under an agreed protocol. \\
\addlinespace[1.5pt]
Robustness & Directions or subspaces agree across repetitions that vary the sampled examples, analysis choices, or model-training settings.
& For separately fitted directions or subspaces $U,V$, require $U\approx V$.
Measures include the angle between oriented directions, mean squared cosine of principal angles for equal-dimensional subspaces, and Frobenius distance between orthogonal projectors.
Specify what varies and any alignment needed across activation spaces. \\
\addlinespace[1.5pt]
Invariance & A probe or the direction or subspace it identifies transfers across target-preserving input variations, domains, or value ranges.
& For frozen source probe $a$ and target distribution $D_t$, require $L_{D_t}(a)\leq\epsilon$ or $L_{D_t}(a)\leq L_{\mathrm{ref}}+\delta$ with within-domain reference error $L_{\mathrm{ref}}$ and allowed increase $\delta$.
For structural agreement, require $U\approx V$ for separate source and target fits. \\
\addlinespace[1.5pt]
Structural correspondence & Objects assigned to target values preserve a specified relation.
In a hierarchy, successive refinements may correspond to approximately orthogonal vector differences under a specified inner product.
& Let $\phi$ assign objects in the representation space to target values.
Test whether the assigned objects approximately satisfy the counterpart of the target relation.
For a pair $(u,v)$ or a tuple $\mathbf c$ of target values, compare target distance $\rho$ or operation $f$ with the corresponding $d$ or $g$ in the representation space.
\par $\displaystyle \begin{gathered}d\!\left(\phi(u),\phi(v)\right)\approx\rho(u,v),\\ g\!\left(\phi(\mathbf c)\right)\approx\phi\!\left(f(\mathbf c)\right).\end{gathered}$
\par On tuples, $\phi$ acts on each component.
Specify how $\phi$ is constructed and which forms of the counterpart relation are allowed.
Freeze fitted transformations before evaluating held-out pairs or tuples. \\
\addlinespace[1.5pt]
Necessity & Selectively removing candidate information prevents the specified behavior at the required fidelity.
& Let $L_B(I)$ be expected behavioral error for intervention $I$ in background $B$. With no edit $I_0$ and selective removal $I_-$, require
\par $\displaystyle L_B(I_0)\leq\epsilon<L_B(I_-)$.
\par For necessity and causal sufficiency, fix the inputs and background conditions. Specify where the edit acts, how it reduces or sets candidate information, and which other information it should preserve there. Assess selectivity with measurements and matched control edits. \\
\addlinespace[1.5pt]
Sufficiency & Setting candidate content produces the predicted behavior (causal).
The representation and transformations explain ordinary computation and intervention effects (mechanistic).
& \emph{Causal.} For each input and target content $c$, score the edited and unedited outputs against the same predicted behavior.
Let $L_B^*(I)$ be expected error under $I$ against that prediction. For a selective edit $I_c$ setting content to $c$, require $L_B^*(I_c)\leq\epsilon<L_B^*(I_0)$.
\par \emph{Mechanistic.} Fix the correspondence between the mechanism's variables and internal model measurements.
Under corresponding interventions $I$ on the model and mechanism, let $\Delta_k(x,I)$ measure discrepancies in internal states ($k=\mathrm{int}$) or outputs ($k=\mathrm{out}$).
Let $j$ index the conditions, with one for ordinary runs ($I=I_0$) and one per specified intervention family.
For condition $j$, let $D_j$ be the distribution of $(x,I)$ and $\epsilon_{j,k}$ the bound on mean discrepancy $k$.
\par Require $\displaystyle \E_{(x,I)\sim D_j}[\Delta_k(x,I)]\leq\epsilon_{j,k}$ for every $j$ and both $k$. \\
\bottomrule
\end{tabularx}
\caption{Informal statements and formal criteria for the seven claim categories.}
\label{tab:claim-criteria}
\end{table}

\clearpage
\twocolumn

\appendixsection{Expanded Evidence Comparison}
\label{sec:evidence-comparison}

\begingroup
\linespread{.94}\selectfont
Table~\ref{tab:evidence-full} compares 30 studies that empirically evaluate at least one of the seven claims in Figure~\ref{fig:claims}.
We selected 11 studies from an OpenAlex screening corpus, using citation rank to prioritize papers for inspection.
The other 19 studies, drawn from the broader literature review, cover all seven claim categories and include favorable and contrary findings.

On 30 July 2026, we searched OpenAlex full text for \emph{linear representation hypothesis} in works whose primary field was computer science.
For Figure~\ref{fig:lrh-mentions}, we queried OpenAlex across all fields with \texttt{search.exact} on 31 July.
The computer-science search returned 651 records. We grouped them by normalized title, yielding 567 candidates.
For records with an empty normalized title, we grouped by the first available identifier, checking arXiv ID, DOI, and OpenAlex ID in that order.
We kept the earliest recorded publication year in each group.
Of the 567 candidates, 519 matched a Semantic Scholar record \citep{ammar2018semantic}.
We sought PDFs for all 311 candidates with at least one citation, in descending order of Semantic Scholar citation count.
We retained 206 PDFs with a phrase match in the text that the section-heading rules identified as the main body (Appendix~\ref{sec:lrh-search}).
The 11 studies selected from this corpus span citation ranks 4--119.

Table~\ref{tab:evidence-main} presents 20 of the 30 studies and covers all seven claim categories.
In Tables~\ref{tab:evidence-main} and~\ref{tab:evidence-full}, we group each study under one claim and report separate ratings for each claim.
Table~\ref{tab:evidence-full} uses SAE for sparse autoencoder, GRU for gated recurrent unit, and IOI for indirect-object identification.

We rate the evidence for each claim using the criteria in Appendix~\ref{sec:claim-formalization}.
Decodability tests measure how accurately a linear probe predicts a target on held-out examples.
Efficiency tests compare probe complexity or the number of labels used for fitting at comparable prediction error, or compare total description lengths.
Robustness concerns agreement between directions or subspaces across repeated analyses.
To assess invariance, a study tests transfer of a probe or the structure it identifies across settings that preserve the meaning of the target.
Structural correspondence requires objects in activation space to preserve specified relations among target values.
Necessity tests compare behavioral fidelity before and after selective removal of candidate information.
We rate causal sufficiency ($S_{\mathrm C}$) and mechanistic sufficiency ($S_{\mathrm M}$) separately.
For causal sufficiency, a test sets candidate content and checks whether the predicted behavior follows.
For mechanistic sufficiency, we assess whether the proposed representation and transformations explain ordinary computation and predict intervention effects.
The causal ratings refer to the reported activation sites, background conditions, intervention procedures, and behavioral metrics.

Each rating records the strength and direction of a study's evidence for one claim.
The tests in a study's row can address different representations or targets.
Limited denotes a narrow or indirect analysis, moderate a direct test under restricted conditions, and strong multiple direct tests within a study.
Mixed denotes materially different outcomes across conditions, and counterevidence denotes a conflict with the claim as tested.
We mark a claim as untested when the study reports no analysis that addresses its criterion.
An edit that sets candidate content and shifts behavior toward the target can provide partial evidence for causal sufficiency.
The formal criterion requires the edited behavior to reach the specified fidelity and the unedited baseline to fall short of it under the same background conditions.

Table~\ref{tab:evidence-rationales} gives the rationale and source pages for each rating.
The robustness ratings illustrate the distinction between limited evidence and an untested claim.
\citet[Fig.~5]{park2025geometry} found that parent concept vectors in the WordNet noun hierarchy were nearly orthogonal to the differences between child and parent vectors.
This relation also held when they re-estimated the vectors from 70\% of the tokens, sampled independently for each synset, giving indirect evidence for agreement across fits.
\citet[Sec.~3.4]{jobanputra2025subtract} reported little variation in sign-probe accuracy across five runs, leaving agreement between the fitted directions untested.

LLMs drafted the initial ratings and summaries, which we checked against the papers.
In October, three Codex agents each reviewed a different set of ten studies. A coordinating agent adjudicated their ratings against the sources.
A later automated review flagged disputed judgments, which we checked against the papers and relevant release code.

One author reassessed 32 study--claim pairs from 20 papers, four per column, using the same rubric and suggested source pages with the October ratings hidden.
The assessments agreed on whether studies reported evidence in 26/32 cases (81\%, Cohen's $\kappa = 0.54$).
Of the 20 cases both graded, they agreed on direction in 15 (unweighted $\kappa = 0.46$) and strength in 10 (linearly weighted $\kappa = 0.16$).
The ratings support qualitative comparisons. We did not assess agreement between human coders.
\par
\endgroup

%

\clearpage
\onecolumn

\begin{table}[H]
\centering
\fontsize{8.1}{8.3}\selectfont
\setlength{\tabcolsep}{\dimexpr1.2pt-(\textwidth-26.5mm-24pt)/790\relax}
\setlength{\abovecaptionskip}{5.6378pt}
\setlength{\extrarowheight}{.25pt}
\renewcommand{\arraystretch}{1.02}
\captionsetup{font=footnotesize}
\let\TableEvidenceSquare\EvidenceSquare
\renewcommand{\EvidenceSquare}[3]{%
  \scalebox{.9}{\TableEvidenceSquare{#1}{#2}{#3}}%
}
\renewcommand{\ECRow}[2]{%
  \addlinespace[.75pt]%
  \rowcolor{tableheader}%
  \multicolumn{11}{@{}l@{}}{%
    \hspace{2pt}\color{white}\bfseries
    \rule{0pt}{1.6ex}#2%
  }\\%
}
\begin{tabularx}{\textwidth}{@{}
  >{\raggedright\arraybackslash}p{\dimexpr27.5mm+55mm/79\relax}
  >{\raggedright\arraybackslash}p{\dimexpr28.5mm+57mm/79\relax}
  *{6}{>{\centering\arraybackslash}m{3.15mm}}
  *{2}{>{\centering\arraybackslash}m{3.8mm}}
  >{\raggedright\arraybackslash}X@{}}
\toprule
\textbf{Study and target} & \textbf{Representation} &
\textbf{D} & \textbf{E} & \textbf{R} & \textbf{I} & \makebox[0pt]{\textbf{SC}} & \textbf{N} & \makebox[0pt]{$\mathbf{S}_{\mathrm C}$} & \makebox[0pt]{$\mathbf{S}_{\mathrm M}$} &
\textbf{Key result and limitation} \\
\midrule
\ECRow{1}{Decodability}
\citet{jobanputra2025subtract}: subtraction sign & Linear sign direction &
\EvSupport{1} & \EvUntested & \EvUntested & \EvUntested & \EvUntested & \EvUntested & \EvUntested & \EvUntested &
Sign probes are near perfect despite omitted minus signs; the evaluation split is undocumented. \\

\citet{kadlcik2025accurate}: number-token identity & Sinusoidal code; linear class scores &
\EvSupport{3} & \EvUntested & \EvUntested & \EvUntested & \EvUntested & \EvUntested & \EvSupport{1} & \EvUntested &
Linear identity scores mostly succeed; OLMo 2 32B fails. Four embedding repairs improve arithmetic. \\
\ECRow{2}{Efficiency}
\citet{yao2026adaptivek}: text complexity & Linear complexity direction &
\EvSupport{3} & \EvSupport{2} & \EvUntested & \EvUntested & \EvUntested & \EvUntested & \EvUntested & \EvUntested &
Ridge and a 256-unit MLP have similar Pythia errors; targets are composite LLM ratings. \\

\citet{fu2026convergent}: modular residues & Fourier spectra; modular directions &
\EvMixed{3} & \EvSupport{2} & \EvUntested & \EvUntested & \EvSupport{1} & \EvUntested & \EvUntested & \EvUntested &
Residue decoding varies across settings. Linear probes often match larger MLPs, and spectra show periodicity. \\
\ECRow{3}{Robustness}
\citet{chanin2025absorption}: first-letter identity & Linear probes; SAE directions &
\EvSupport{3} & \EvUntested & \EvAgainst{1} & \EvUntested & \EvUntested & \EvSupport{1} & \EvMixed{3} & \EvUntested &
Linear probes outperform SAE recovery; feature assignment and replacement effects vary with settings. \\
\citet{paulo2026sparse}: SAE features & SAE encoder/decoder directions &
\EvUntested & \EvUntested & \EvAgainst{3} & \EvUntested & \EvUntested & \EvUntested & \EvUntested & \EvUntested &
Feature sets vary across identical-data seeds; encoder/decoder matches depend on SAE settings. \\
\citet{gerasimov2026unstable}: SAE decoder features & Decoder directions; shared subspaces &
\EvUntested & \EvUntested & \EvMixed{3} & \EvUntested & \EvUntested & \EvSupport{1} & \EvUntested & \EvUntested &
Decoder directions vary across seeds; subspaces recur, and masking changes reconstruction and loss. \\

\ECRow{4}{Invariance}
\citet{gurnee2023language}: space and time & Space/time maps; selected neurons &
\EvSupport{3} & \EvSupport{3} & \EvUntested & \EvSupport{2} & \EvUntested & \EvSupport{1} & \EvSupport{1} & \EvUntested &
Probe transfer is partial, with weak NYC results; interventions manipulate selected neurons. \\
\citet{marks2024geometry}: factual truth & Probe and mean-difference directions &
\EvSupport{3} & \EvUntested & \EvUntested & \EvMixed{3} & \EvUntested & \EvUntested & \EvSupport{2} & \EvUntested &
Truth transfer varies across domains and negations; steering also depends on the fitted estimator. \\
\citet{bao2025probing}: factual truth & Linear truth-label probes &
\EvSupport{3} & \EvSupport{2} & \EvUntested & \EvMixed{3} & \EvUntested & \EvUntested & \EvUntested & \EvUntested &
QA accuracy and calibration vary; negation pairs reuse facts, and context-grounding changes the target. \\
\citet{park2024linear}: analogy and language & Unembedding and steering directions &
\EvSupport{2} & \EvUntested & \EvSupport{1} & \EvSupport{2} & \EvSupport{2} & \EvUntested & \EvSupport{2} & \EvUntested &
Alignment has exceptions; language directions transfer; additions use contexts where the model predicts king. \\
\citet{sakata2026hierarchy}: concept hierarchies & Parent directions; low-rank inverse maps &
\EvSupport{3} & \EvSupport{2} & \EvUntested & \EvMixed{2} & \EvSupport{1} & \EvUntested & \EvMixed{2} & \EvUntested &
Lower ranks retain parent accuracy. Decoding transfers across domains with low subspace overlap. \\

\ECRow{5}{Structural correspondence}
\citet{csordas2024recurrent}: small GRU sequences & Magnitude-based onion code &
\EvAgainst{3} & \EvUntested & \EvUntested & \EvUntested & \EvSupport{2} & \EvUntested & \EvSupport{3} & \EvSupport{1} &
Linear probes fail in the smallest autoregressive GRUs. Gate patterns and scaled edits support magnitude-based storage. \\
\citet{engels2025notall}: weekdays and months & Two-dimensional circular features &
\EvUntested & \EvUntested & \EvSupport{1} & \EvSupport{1} & \EvSupport{3} & \EvUntested & \EvSupport{3} & \EvUntested &
Edits shift logits with components outside the plane at their mean. A weekday probe is fit in a corpus-derived plane. \\
\citet{hernandez2024linearity}: subject--object relations & Linear maps to object states &
\EvMixed{3} & \EvSupport{2} & \EvUntested & \EvSupport{2} & \EvMixed{3} & \EvUntested & \EvSupport{2} & \EvUntested &
Selected relations retain first-token agreement at lower ranks. Fixed maps transfer to subject-only prompts. \\
\citet{merullo2025linear}: factual relations & Linear maps to object states &
\EvMixed{2} & \EvUntested & \EvUntested & \EvUntested & \EvMixed{3} & \EvUntested & \EvMixed{2} & \EvUntested &
Map predictions and edits vary by relation; pretraining co-occurrence correlates with intervention scores. \\
\citet{lee2026tensor}: Othello board states & Tensor-product bindings &
\EvSupport{3} & \EvSupport{3} & \EvSupport{2} & \EvUntested & \EvSupport{3} & \EvUntested & \EvSupport{2} & \EvUntested &
Factorized linear probes save parameters; fitted directions agree, and per-board searches aid edits. \\
\citet{park2025geometry}: categorical and hierarchical concepts & Final-layer directions and polytopes &
\EvUntested & \EvUntested & \EvSupport{1} & \EvUntested & \EvSupport{3} & \EvUntested & \EvSupport{1} & \EvUntested &
Unembedding vectors reflect the WordNet hierarchy. The output weights predict shifts in token log-odds. \\

\ECRow{6}{Necessity}
\citet{arditi2024refusal}: refusal & Selected mean-difference direction &
\EvUntested & \EvUntested & \EvUntested & \EvUntested & \EvUntested & \EvSupport{3} & \EvSupport{3} & \EvSupport{1} &
All-layer ablation suppresses refusal; single-layer addition induces it across 13 models, with TruthfulQA degradation. \\
\citet{marshall2025refusal}: refusal & Direction and harmless reference &
\EvUntested & \EvUntested & \EvUntested & \EvUntested & \EvUntested & \EvMixed{1} & \EvSupport{2} & \EvUntested &
Reference-based edits change refusal across ten models. Directional removal disrupts generation in an RWKV example. \\
\citet{tigges2023linear}: sentiment & Sentiment directions; traced circuits &
\EvSupport{3} & \EvUntested & \EvSupport{3} & \EvMixed{2} & \EvSupport{1} & \EvSupport{3} & \EvSupport{3} & \EvSupport{1} &
Ablation impairs sentiment classification. Sentiment projections usually reverse sign at negated words. \\

\ECRow{7}{Sufficiency}
\citet{heinzerling2024monotonic}: expressed numeric properties & Low-dimensional PLS subspaces &
\EvSupport{2} & \EvSupport{3} & \EvUntested & \EvUntested & \EvSupport{2} & \EvUntested & \EvMixed{3} & \EvUntested &
PLS scores use development labels preprocessed across splits; monotonic edits also alter other properties. \\
\citet{jahanparast2026opinions}: survey responses & Linear response scores; SAE directions &
\EvSupport{3} & \EvSupport{3} & \EvUntested & \EvUntested & \EvUntested & \EvUntested & \EvSupport{2} & \EvUntested &
Probes rival MLPs on survey labels; SAE swaps are evaluated with a different model and prompt distribution. \\
\citet{levy2025base10}: decimal digits & Circular digit codes &
\EvSupport{3} & \EvUntested & \EvUntested & \EvSupport{1} & \EvSupport{2} & \EvUntested & \EvSupport{1} & \EvUntested &
PCA of unedited activations reveals cycles; digit probes partly transfer to words; scaled reversals give 10--15\% exact control. \\
\citet{nanda2023emergent}: player-relative state & Linear square--state directions &
\EvSupport{3} & \EvUntested & \EvUntested & \EvUntested & \EvUntested & \EvUntested & \EvSupport{3} & \EvSupport{1} &
Relative-state edits reproduce counterfactual legal moves; attention partly explains empty squares. \\
\citet{wurgaft2026manifold}: cyclic and sequential concepts & Curved concept manifolds &
\EvUntested & \EvUntested & \EvUntested & \EvUntested & \EvSupport{2} & \EvUntested & \EvSupport{2} & \EvUntested &
Manifold edits preserve components that straight paths replace, confounding the geometry comparison. \\
\citet{feucht2026arithmetic}: addition and cycles & Circular codes; sum harmonics &
\EvSupport{2} & \EvUntested & \EvUntested & \EvSupport{2} & \EvSupport{3} & \EvSupport{3} & \EvSupport{3} & \EvSupport{2} &
Held-out harmonic probes and transferred patches support addition; cyclic conversion is unresolved. \\
\citet{kantamneni2025trigonometry}: integer arithmetic & Linear and periodic helix &
\EvUntested & \EvUntested & \EvUntested & \EvSupport{1} & \EvSupport{3} & \EvSupport{2} & \EvSupport{3} & \EvSupport{2} &
Helix patches recover part of the clean-answer logit effect. The operation producing the sum helix is unresolved. \\
\citet{makelov2023subspace}: factual recall and IOI & MLP and residual-stream directions &
\EvSupport{1} & \EvUntested & \EvSupport{2} & \EvUntested & \EvUntested & \EvSupport{1} & \EvSupport{3} & \EvMixed{3} &
Residual projections separate examples by name position. Illusory MLP patches recruit dormant pathways. \\
\citet{zhou2024fourier}: integer addition & Low/high-frequency Fourier components &
\EvUntested & \EvUntested & \EvUntested & \EvUntested & \EvSupport{3} & \EvSupport{3} & \EvUntested & \EvSupport{2} &
Frequency ablation in integer addition predicts magnitude and modular errors, explaining part of the addition computation. \\
\bottomrule
\end{tabularx}
\caption[Evidence for each claim across the reviewed studies.]{Evidence for each claim across the reviewed studies.
D, E, R, I, SC, and N denote the first six categories in Figure~\ref{fig:claims}; the seventh, sufficiency, has separate causal ($S_{\mathrm C}$) and mechanistic ($S_{\mathrm M}$) assessments.
\par\smallskip
Markers indicate \protect\EvSupport{1}\,limited, \protect\EvSupport{2}\,moderate, or \protect\EvSupport{3}\,strong positive evidence; \protect\EvMixed{2}\,mixed evidence; \protect\EvAgainst{2}\,counterevidence; and \protect\EvUntested\,no reported test.
Filled area gives qualitative evidence strength, not effect size.}
\label{tab:evidence-full}
\end{table}

\clearpage
\begingroup
\setlength{\intextsep}{0pt}
\hypersetup{urlcolor=deepblue}
\newcommand{\RationaleTableFormat}{%
  \centering
  \fontsize{8}{8.2}\selectfont
  \setlength{\tabcolsep}{0pt}%
  \captionsetup{font=footnotesize,skip=3pt}%
  \rowcolors{2}{white}{lightgray!60}%
}
\newcommand{\RatingLegend}{%
  Grades 1--3 denote limited, moderate and strong evidence. Signs indicate support ($+$), mixed evidence ($\pm$) or counterevidence ($-$).
  Parentheses give PDF pages.
  D = decodability, E = efficiency, R = robustness, I = invariance, SC = structural correspondence,
  N = necessity, $S_{\mathrm C}$ = causal sufficiency and $S_{\mathrm M}$ = mechanistic sufficiency.%
}
\def\FirstRatingPage#1,#2\relax{\StartOfRatingRange#1-\relax}
\def\StartOfRatingRange#1-#2\relax{#1}
\newcommand{\RatingPages}[1]{%
  \href{\StudyPDF\#page=\FirstRatingPage#1,\relax}{{\fontsize{7.5}{8}\selectfont (#1)}}%
}
\newcommand{\Rated}[4]{%
  \mbox{\textbf{#1}\,\ensuremath{#2}}~#3 \RatingPages{#4}.\hskip .45em plus .1em\relax\ignorespaces
}
\newcommand{\Untested}[3]{%
  \textbf{#1}~#2 \RatingPages{#3}.\hskip .45em plus .1em\relax\ignorespaces
}
\newcommand{\RatingStudy}[4]{%
  \citet{#1} & \def\StudyPDF{#2}#3\unskip
  \hspace{.65em}\textit{Untested}\enspace #4\unskip\\
  \addlinespace[.65pt]%
}
\begin{table}[H]
\RationaleTableFormat
\caption[Rationales for the evidence ratings.]{Rationales for Table~\ref{tab:evidence-full}.
\RatingLegend}
\label{tab:evidence-rationales}
\begin{tabularx}{\linewidth}{@{}>{\raggedright\arraybackslash}p{48pt}@{\hspace{4pt}}>{\raggedright\arraybackslash}X@{}}
\toprule
\textbf{Study} & \textbf{Reported findings and untested claims} \\
\midrule

\RatingStudy{jobanputra2025subtract}{https://arxiv.org/pdf/2511.02795v1}{%
  \Rated{D}{+1}{Sign probes approach 100\% accuracy in three models, but the test split is undocumented}{4,9}%
}{%
  \Untested{E}{Accuracy only}{4,9}
  \Untested{R}{Five runs compare scores only}{9}
  \Untested{I}{Separate scores by tokenization}{9}
  \Untested{SC}{Binary sign labels only}{2--4}
  \Untested{N}{Omitted signs observed without ablation}{4--5}
  \Untested{$S_{\mathrm C}$}{Prompts and tuning change outputs}{4--5}
  \Untested{$S_{\mathrm M}$}{Sign generation unexplained}{4--5}%
}

\RatingStudy{kadlcik2025accurate}{https://aclanthology.org/2025.emnlp-main.1356.pdf}{%
  \Rated{D}{+3}{Linear scores recover withheld number tokens in 20-fold tests across most models}{2--3}
  \Rated{$S_{\mathrm C}$}{+1}{Repairing four embeddings reduces errors on selected arithmetic prompts}{4}%
}{%
  \Untested{E}{No cost at matched accuracy}{2--3}
  \Untested{R}{Classifier factors visualized across regularizers}{3,7,10}
  \Untested{I}{One token range}{2--3}
  \Untested{SC}{No numerical relation tested against the observed waves}{3,8--9}
  \Untested{N}{Embedding repair without erasure}{4}
  \Untested{$S_{\mathrm M}$}{Head attributions leave arithmetic unexplained}{7--8,10}%
}

\RatingStudy{yao2026adaptivek}{https://aclanthology.org/2026.findings-acl.1187.pdf}{%
  \Rated{D}{+3}{Ridge predicts LM-rated complexity on held-out texts across models}{4--6}
  \Rated{E}{+2}{Ridge nearly matches a larger MLP on Pythia}{5--6}%
}{%
  \Untested{R}{Layer sweeps compare scores}{5--6,19}
  \Untested{I}{Separate probes per model and layer}{13,15}
  \Untested{SC}{The sparsity schedule is imposed}{4--5}
  \Untested{N}{SAE ablations target other features}{16--20}
  \Untested{$S_{\mathrm C}$}{The predictor sets SAE sparsity}{4--5}
  \Untested{$S_{\mathrm M}$}{The algorithm specifies the SAE sparsity rule}{4--5}%
}

\RatingStudy{fu2026convergent}{https://arxiv.org/pdf/2604.20817v2}{%
  \Rated{D}{\pm 3}{Cohen's $\kappa$ for residue predictions varies from high to chance across settings}{4,6--10}
  \Rated{E}{+2}{Linear residue probes often match a larger MLP}{6,28--29}
  \Rated{SC}{+1}{Unedited embeddings show peaks at expected periods}{3--7}%
}{%
  \Untested{R}{Fourier magnitudes discard orientation}{7--10}
  \Untested{I}{Probes refitted per condition}{7--10}
  \Untested{N}{Training changes the whole model}{7--10}
  \Untested{$S_{\mathrm C}$}{Residues predicted without edits}{7--10,30}
  \Untested{$S_{\mathrm M}$}{Spectra leave arithmetic unexplained}{6--10}%
}

\RatingStudy{chanin2025absorption}{https://proceedings.neurips.cc/paper_files/paper/2025/file/764ff7477b8e24dbe01531f6791e8bdf-Paper-Conference.pdf}{%
  \Rated{D}{+3}{Logistic probes accurately predict first letters on the held-out 20\% of tokens across layers}{4--5}
  \Rated{R}{-1}{Letter latents vary with SAE width and sparsity. Direction agreement is unmeasured}{5--8,22--25}
  \Rated{N}{+1}{One absorbing latent's ablation effect on letter logits depends on its probe-aligned component}{5--6}
  \Rated{$S_{\mathrm C}$}{\pm 3}{Letter substitutions shift letter probabilities unevenly across tokens}{21--22}%
}{%
  \Untested{E}{No predictor cost at matched error}{4--5}
  \Untested{I}{One spelling template}{4--5}
  \Untested{SC}{Hierarchy illustrated in a toy model}{5--8}
  \Untested{$S_{\mathrm M}$}{Downstream spelling operations untraced}{5--6}%
}

\RatingStudy{paulo2026sparse}{https://proceedings.iclr.cc/paper_files/paper/2026/file/3c1fe56b043848b211030c202764c6a7-Paper-Conference.pdf}{%
  \Rated{R}{-3}{Many SAE directions fail to match after refitting on identical data with different seeds}{2--4,11}%
}{%
  \Untested{D}{A separate LM scores text explanations}{5--6}
  \Untested{E}{Dictionary size tested against overlap}{6--7}
  \Untested{I}{Seeds vary on identical data}{2--3}
  \Untested{SC}{Cosines compare features across fits}{2--4}
  \Untested{N}{Training settings varied without ablating LM activations}{6--7}
  \Untested{$S_{\mathrm C}$}{Feature matching sets no target}{3--6}
  \Untested{$S_{\mathrm M}$}{Text explanations describe features only}{3--6}%
}

\RatingStudy{gerasimov2026unstable}{https://arxiv.org/pdf/2606.12138v1}{%
  \Rated{R}{\pm 3}{Across seeds, individual decoder vectors vary but their spans recur}{3--4,6}
  \Rated{N}{+1}{Masking feature groups raises next-token loss with uncertain selectivity}{4--5,11--12}%
}{%
  \Untested{D}{Classifiers use SAE vectors or nonlinear features}{13--15,18}
  \Untested{E}{Pooling tests reconstruction}{7--8,13}
  \Untested{I}{Same distribution across SAE fits}{6,18--19}
  \Untested{SC}{Recurrent spans lack a tested semantic relation}{6,18}
  \Untested{$S_{\mathrm C}$}{Masks set no target value}{4--5}
  \Untested{$S_{\mathrm M}$}{Synthetic model explains dictionary ambiguity}{6,18--19}%
}

\RatingStudy{gurnee2023language}{https://proceedings.iclr.cc/paper_files/paper/2024/file/0a6059857ae5c82ea9726ee9282a7145-Paper-Conference.pdf}{%
  \Rated{D}{+3}{Ridge predicts held-out locations and times across six datasets}{3--4}
  \Rated{E}{+3}{A larger MLP gains little over ridge across six datasets and three model sizes}{4--5}
  \Rated{I}{+2}{Transfer to held-out regions and entity types loses calibration, with weak New York City results}{6--7,19--20}
  \Rated{N}{+1}{Zeroing selected neurons raises loss in selected contexts}{15--16}
  \Rated{$S_{\mathrm C}$}{+1}{Setting one neuron shifts decade predictions for three examples}{15--16}%
}{%
  \Untested{R}{Holdouts compare prediction errors}{5--7}
  \Untested{SC}{Probe outputs show relative placement of omitted regions}{6--7,19--20}
  \Untested{$S_{\mathrm M}$}{Single-neuron effects leave computation unresolved}{15--16}%
}

\RatingStudy{marks2024geometry}{https://arxiv.org/pdf/2310.06824v3}{%
  \Rated{D}{+3}{Probes classify held-out statements by truth across datasets}{7--8,18}
  \Rated{I}{\pm 3}{Truth directions transfer across some domains and fail under some negations}{5--8,17}
  \Rated{$S_{\mathrm C}$}{+2}{Truth-direction edits shift label probabilities as predicted in Spanish--English translation judgments}{8--10}%
}{%
  \Untested{E}{Mean-difference fitting has no cost comparator}{6--8}
  \Untested{R}{Estimator accuracies compared without measuring direction agreement}{6--7,20}
  \Untested{SC}{Truth classification tests no logical operation}{5--8}
  \Untested{N}{Edits impose the opposite truth label}{8--10}
  \Untested{$S_{\mathrm M}$}{Patches localize states without explaining truth evaluation}{8--10}%
}

\RatingStudy{bao2025probing}{https://aclanthology.org/2025.findings-acl.38.pdf}{%
  \Rated{D}{+3}{Affine probes classify held-out facts. Context-grounded QA uses consistency labels}{4--9}
  \Rated{E}{+2}{On stronger models logistic probes rival a larger MLP under negation}{3,5,12}
  \Rated{I}{\pm 3}{Statement probes transfer unevenly to QA and often fail on negations of the same facts}{5--9,14}%
}{%
  \Untested{R}{Repeated fits compare score variation}{5--9}
  \Untested{SC}{Classifying conjunctions tests no activation-space operation}{6--7}
  \Untested{N}{Whole-model randomization and answer filtering}{4--5,8--9}
  \Untested{$S_{\mathrm C}$}{Answers filtered after generation}{8--9}
  \Untested{$S_{\mathrm M}$}{Classifiers leave truth evaluation unexplained}{6--9}%
}

\RatingStudy{park2024linear}{https://raw.githubusercontent.com/mlresearch/v235/main/assets/park24c/park24c.pdf}{%
  \Rated{D}{+2}{Language scores separate independent Wikipedia contexts, with no error estimate}{7,21--22}
  \Rated{R}{+1}{Word-pair alignment persists when the tested pair is omitted from the fit}{6,16--17}
  \Rated{I}{+2}{Token-pair directions distinguish languages in Wikipedia contexts}{7,21--22}
  \Rated{SC}{+2}{Counterfactual differences align for 26 of 27 concepts}{6--7,19}
  \Rated{$S_{\mathrm C}$}{+2}{Additions shift target odds in 15 contexts selected to predict \emph{king}}{7--8,23}%
}{%
  \Untested{E}{No decoder-cost comparison}{7,21}
  \Untested{N}{Concept directions added without removal}{7--8}
  \Untested{$S_{\mathrm M}$}{Theory assumes ideal directions}{3--5}%
}

\RatingStudy{sakata2026hierarchy}{https://arxiv.org/pdf/2604.07886v3}{%
  \Rated{D}{+3}{Parent scores generalize to held-out subtrees across four models on initially correct examples}{4--5,21}
  \Rated{E}{+2}{Lower pseudoinverse ranks retain parent accuracy}{7,24}
  \Rated{I}{\pm 2}{Parent decoding transfers across domains despite low subspace overlap}{7--8,23}
  \Rated{SC}{+1}{PCA groups concepts by subtree and depth. Topology compares domains}{8--9,20,26--27}
  \Rated{$S_{\mathrm C}$}{\pm 2}{Edits succeed when the target parent outranks the original. Rates vary by domain}{5--8,21--23}%
}{%
  \Untested{R}{Five fits compare accuracies}{7,17--19}
  \Untested{N}{Edits replace one parent with another}{5--7}
  \Untested{$S_{\mathrm M}$}{Topology leaves hierarchy computation unexplained}{4--5,8--9}%
}

\RatingStudy{csordas2024recurrent}{https://aclanthology.org/2024.blackboxnlp-1.17.pdf}{%
  \Rated{D}{-3}{Linear probes rarely recover whole sequences from the smallest autoregressive GRUs}{3--7,13}
  \Rated{SC}{+2}{Position-scaled replacements outperform constant-scale edits. The fit specifies the form of the scale law}{5--8,12}
  \Rated{$S_{\mathrm C}$}{+3}{Scaled replacements change the intended token and largely preserve other positions across runs}{4,6--7,12}
  \Rated{$S_{\mathrm M}$}{+1}{Gate patterns and denoising partly explain sequence storage}{5--8}%
}{%
  \Untested{E}{Accuracy varies with decoder expressivity}{3--7}
  \Untested{R}{Runs compare scores without comparing fitted directions}{8--9,12--13}
  \Untested{I}{Held-out sequences share one task}{3--5}
  \Untested{N}{Edits replace tokens}{4,6--7}%
}

\RatingStudy{engels2025notall}{https://proceedings.iclr.cc/paper_files/paper/2025/file/d3221cdb27e49d9c1cd35ad254feccfe-Paper-Conference.pdf}{%
  \Rated{R}{+1}{Cluster membership persists across clustering settings. Agreement between fitted planes is unmeasured}{23}
  \Rated{I}{+1}{Corpus-derived planes organize calendar prompts after recalibration}{9--10,29}
  \Rated{SC}{+3}{Weekdays, months and intermediate temporal expressions follow cyclic order}{4--10}
  \Rated{$S_{\mathrm C}$}{+3}{Circular edits shift calendar logits in two models with other activations set to their mean}{8--9,26}%
}{%
  \Untested{D}{Circle fit lacks held-out decoding error}{8--9,26}
  \Untested{E}{Dimension comparisons measure edit effects}{8--9}
  \Untested{N}{Ablation keeps the circle and removes its complement}{8--9,26}
  \Untested{$S_{\mathrm M}$}{Patching localizes stages. The proposed algorithm is untested}{27--32}%
}

\RatingStudy{hernandez2024linearity}{https://proceedings.iclr.cc/paper_files/paper/2024/file/2b6d7285306fe896fca9b2e9a02ff6ec-Paper-Conference.pdf}{%
  \Rated{D}{\pm 3}{Affine LLaMA-13B scores predict first tokens for held-out subjects with varying success}{3--6,19--21}
  \Rated{E}{+2}{Truncated maps retain first-token accuracy for selected relations (\href{https://github.com/evandez/relations/blob/1b9ec3cf2b8368e42bde7e80fcef384312a6ec07/src/sweeps.py}{code})}{16}
  \Rated{I}{+2}{A fixed few-shot affine map performs similarly on subject-only inputs}{8,18,20}
  \Rated{SC}{\pm 3}{Affine maps preserve some relations and fail on others the LM answers correctly}{3--6,23}
  \Rated{$S_{\mathrm C}$}{+2}{Inverse-map edits induce target first tokens on initially correct facts}{4--5,7,22}%
}{%
  \Untested{R}{Rank and layer sweeps compare scores}{14--21}
  \Untested{N}{Inverse maps replace object content}{4--5,7}
  \Untested{$S_{\mathrm M}$}{Map connects endpoints without testing intervening operations}{3--7}%
}

\RatingStudy{merullo2025linear}{https://proceedings.iclr.cc/paper_files/paper/2025/file/b35c6f99df526a798433fabff039bd50-Paper-Conference.pdf}{%
  \Rated{D}{\pm 2}{First-token agreement with OLMo varies by relation. Constant predictions can inflate it}{3--7,16}
  \Rated{SC}{\pm 3}{Subject-to-object maps preserve some relations and fail on others across checkpoints}{3--7,16}
  \Rated{$S_{\mathrm C}$}{\pm 2}{Inverse-map effects vary by relation, model and checkpoint}{6--8,16}%
}{%
  \Untested{E}{Eight-example maps lack a cost comparator}{3--5}
  \Untested{R}{Checkpoint fits compare scores}{16--21}
  \Untested{I}{Transfer tested only for the co-occurrence predictor}{7--9}
  \Untested{N}{Inverse maps substitute an object}{6--7}
  \Untested{$S_{\mathrm M}$}{Co-occurrence correlations leave retrieval unexplained}{3--5,16}%
}
\bottomrule
\end{tabularx}
\end{table}
\clearpage
\begin{table}[H]
\RationaleTableFormat
\ContinuedFloat
\caption[]{Rationales for Table~\ref{tab:evidence-full} (continued).
\RatingLegend}
\begin{tabularx}{\linewidth}{@{}>{\raggedright\arraybackslash}p{48pt}@{\hspace{4pt}}>{\raggedright\arraybackslash}X@{}}
\toprule
\textbf{Study} & \textbf{Reported findings and untested claims} \\
\midrule

\RatingStudy{lee2026tensor}{https://arxiv.org/pdf/2605.09967v1}{%
  \Rated{D}{+3}{Factorized linear scores recover player-relative states on held-out Othello boards}{3--4,6}
  \Rated{E}{+3}{Factorization saves parameters at about 99\% accuracy and beats matched-cost probes}{4,7}
  \Rated{R}{+2}{Factorized and ordinary probe directions align less closely under stronger compression}{6--7,15}
  \Rated{SC}{+3}{Role-vector distances recover board neighborhoods better than random controls}{7--9}
  \Rated{$S_{\mathrm C}$}{+2}{Square edits change legal moves after a coefficient search per board}{5--6}%
}{%
  \Untested{I}{Separate probe fitted to randomized boards}{7--9}
  \Untested{N}{Setting a square to empty specifies its state}{5--6}
  \Untested{$S_{\mathrm M}$}{Native tensor operations unverified}{9,15}%
}

\RatingStudy{park2025geometry}{https://proceedings.iclr.cc/paper_files/paper/2025/file/be7430d22a4dae8516894e32f2fcc6db-Paper-Conference.pdf}{%
  \Rated{R}{+1}{Hierarchy relations persist across word subsamples and estimators, indirectly supporting direction agreement}{8--10,18--23}
  \Rated{SC}{+3}{Hierarchy relations replicate across models and persist when word-set inclusion is broken}{8--10,18--23}
  \Rated{$S_{\mathrm C}$}{+1}{Output weights predict log-odds shifts. Generation is untested}{8,18}%
}{%
  \Untested{D}{WordNet category prediction uses unembedding weights}{6--8,17}
  \Untested{E}{No prediction cost at matched accuracy}{6--8}
  \Untested{I}{Words held out within one vocabulary}{6--8}
  \Untested{N}{Final-layer additions without removal}{8,18}
  \Untested{$S_{\mathrm M}$}{Theory assumes ideal contexts}{3,10}%
}

\RatingStudy{arditi2024refusal}{https://proceedings.neurips.cc/paper_files/paper/2024/file/f545448535dfde4f9786555403ab7c49-Paper-Conference.pdf}{%
  \Rated{N}{+3}{All-layer ablation suppresses refusal across 13 models and degrades TruthfulQA}{4--7,29}
  \Rated{$S_{\mathrm C}$}{+3}{Single-layer additions induce refusal on harmless prompts across models}{4--7}
  \Rated{$S_{\mathrm M}$}{+1}{In one model a suffix redirects attention and reduces heads' contributions to the refusal direction}{8--10,31}%
}{%
  \Untested{D}{Behavioral selection without held-out classification}{3--4,18}
  \Untested{E}{Intervention selection compares no decoder costs}{3--5}
  \Untested{R}{Behavior replicated without direction comparison}{3--5}
  \Untested{I}{Model-specific fits and system-prompt sensitivity}{6--7,34}
  \Untested{SC}{Refusal behavior tests no semantic relation}{3--4,34}%
}

\RatingStudy{marshall2025refusal}{https://arxiv.org/pdf/2411.09003v3}{%
  \Rated{N}{\pm 1}{Removal can suppress refusal and disrupts coherence in an RWKV example}{4--6}
  \Rated{$S_{\mathrm C}$}{+2}{Edits relative to a harmless reference change refusal across ten models, sometimes nonmonotonically}{4--6,9--10}%
}{%
  \Untested{D}{No held-out refusal classification}{2--6}
  \Untested{E}{Affine edits lack a decoder-cost comparator}{2--6}
  \Untested{R}{Model-specific fits without direction comparison}{6--7}
  \Untested{I}{Prompt curves compare edit effects across classes}{4--6,9--11}
  \Untested{SC}{Refusal curves measure behavior}{4--6}
  \Untested{$S_{\mathrm M}$}{Derivation explains the edit alone}{2--5}%
}

\RatingStudy{tigges2023linear}{https://aclanthology.org/2024.blackboxnlp-1.5.pdf}{%
  \Rated{D}{+3}{A two-centroid classifier predicts held-out word sentiment. Extreme projections track sentiment in natural text}{5,15--16,21}
  \Rated{R}{+3}{Within models, sentiment directions agree across estimators}{4,19--20}
  \Rated{I}{\pm 2}{An adjective probe transfers to verbs but often fails on adverbs}{2--3,15--16}
  \Rated{SC}{+1}{The sentiment projection usually changes sign across layers at negated tokens in 27 examples}{5}
  \Rated{N}{+3}{Sentiment ablation impairs SST relative to random ablation. Accuracy also drops on initially correct IMDB reviews}{6,8}
  \Rated{$S_{\mathrm C}$}{+3}{Patching along the sentiment direction reverses judgments on toy prompts and some selected SST phrases}{5--6,21}
  \Rated{$S_{\mathrm M}$}{+1}{Path patching traces part of a toy sentiment circuit}{7,24--26}%
}{%
  \Untested{E}{Dimension sweeps test intervention success}{17,23}%
}

\RatingStudy{heinzerling2024monotonic}{https://aclanthology.org/2024.acl-short.18.pdf}{%
  \Rated{D}{+2}{PLS predicts development-set values. The \href{https://github.com/bheinzerling/numeric-property-repr/tree/1f5c2b276f1f9b1d7e37d1f15bebc4a1e9713194}{code} preprocesses labels across splits}{3,13--15}
  \Rated{E}{+3}{PLS matches PCA with fewer components across properties and models}{3,13--15}
  \Rated{SC}{+2}{Projections order held-out values and signed edits yield graded changes}{4--5,15}
  \Rated{$S_{\mathrm C}$}{\pm 3}{Edits often change target values as predicted but also alter other properties}{4--6,19--21}%
}{%
  \Untested{R}{Model comparisons report scores}{3,13--15}
  \Untested{I}{Held-out entities share the fitting distribution}{4,15}
  \Untested{N}{Edits add property-directed patches}{4,17}
  \Untested{$S_{\mathrm M}$}{Output trajectories leave retrieval unexplained}{4,6}%
}

\RatingStudy{jahanparast2026opinions}{https://proceedings.iclr.cc/paper_files/paper/2026/file/ebfd0d632e950922baad6ecb64cdc407-Paper-Conference.pdf}{%
  \Rated{D}{+3}{Affine scores predict human response distributions on unseen questions across groups}{3--5}
  \Rated{E}{+3}{Logistic probes rival larger MLPs across models and answer counts}{4--5,16}
  \Rated{$S_{\mathrm C}$}{+2}{Feature swaps shift held-out responses toward another group's model distribution, with variable gains}{8--10,22}%
}{%
  \Untested{R}{SAE sweeps compare feature scores}{7--8,21}
  \Untested{I}{Fixed-probe transfer across prompts or populations undocumented}{5,17,20}
  \Untested{SC}{No metric tested on opinions}{3--5}
  \Untested{N}{Swap combines removal and insertion}{8--10}
  \Untested{$S_{\mathrm M}$}{Features identified without explaining answer computation}{7--10}%
}

\RatingStudy{levy2025base10}{https://aclanthology.org/2025.naacl-short.33.pdf}{%
  \Rated{D}{+3}{Linear sine and cosine scores identify held-out digits across models}{3,11}
  \Rated{I}{+1}{A numeral probe partly transfers to words for zero to fifty}{10}
  \Rated{SC}{+2}{Unedited activations form ordered digit arcs. Reversals test a cyclic shift}{3--4,9--10}
  \Rated{$S_{\mathrm C}$}{+1}{Reversing a digit in its circular subspace gives the requested number on 10--15\% of copying trials}{4,10}%
}{%
  \Untested{E}{Probe and base comparisons measure accuracy}{3,11}
  \Untested{R}{Fitted digit planes not compared across models}{3,9--11}
  \Untested{N}{Digit reversal sets another value}{4,10}
  \Untested{$S_{\mathrm M}$}{Digit geometry leaves arithmetic unexplained}{5}%
}

\RatingStudy{nanda2023emergent}{https://aclanthology.org/2023.blackboxnlp-1.2.pdf}{%
  \Rated{D}{+3}{Linear probes recover player-relative square states on held-out games across layers}{3,13--14}
  \Rated{$S_{\mathrm C}$}{+3}{Flips and erasures recover counterfactual legal moves on held-out boards}{4,6--7}
  \Rated{$S_{\mathrm M}$}{+1}{Attention weights partly explain empty-square detection}{5--7}%
}{%
  \Untested{E}{Nonlinear comparator predicts absolute colors}{3,13}
  \Untested{R}{Cross-layer comparisons change the activation site}{13--15}
  \Untested{I}{One random-game distribution}{3,13}
  \Untested{SC}{Square labels test no board metric}{3--4}
  \Untested{N}{Tile erasure sets a square to empty}{4,6--7}%
}

\RatingStudy{wurgaft2026manifold}{https://arxiv.org/pdf/2605.05115v1}{%
  \Rated{SC}{+2}{Calendar centroids form cycles. Sequential fits use known order and distances track output geometry}{3--5,26--28}
  \Rated{$S_{\mathrm C}$}{+2}{Manifold edits induce ordered outputs. The straight-path baseline also replaces activations outside the subspace}{6--8,28}%
}{%
  \Untested{D}{Centroid interpolation without held-out prediction}{3,26--27}
  \Untested{E}{Path comparisons test steering}{6--8}
  \Untested{R}{No repeated fits within a domain}{3,9,26}
  \Untested{I}{New manifold fitted in each domain}{3,10--12}
  \Untested{N}{Paths substitute concept values}{6--8}
  \Untested{$S_{\mathrm M}$}{Fitted geometry and paths optimized to match outputs}{8--9,28--29}%
}

\RatingStudy{feucht2026arithmetic}{https://arxiv.org/pdf/2605.01148v1}{%
  \Rated{D}{+2}{The \href{https://github.com/goodfire-ai/arithmetic-wild/blob/d03024a9243e3cd6902b166244700d8aed20505e/src/fourier_probes/fourier_probes_sweep.py}{code} tests harmonic probes on held-out prompts and includes operand 200 beyond the reported range}{5--6,35,46}
  \Rated{I}{+2}{Addition probes partly transfer to cyclic tasks, with ambiguous weekday alignment}{6,27--28,35,42--44}
  \Rated{SC}{+3}{Neuron periods and Fourier edits track numerical cycles}{4--10}
  \Rated{N}{+3}{Removing 28 neurons impairs four arithmetic tasks. Ablating parity neurons induces parity errors}{8--10,48}
  \Rated{$S_{\mathrm C}$}{+3}{Sum patches change answers as predicted within and across tasks. Fourier edit effects vary}{3--7,35--36,45}
  \Rated{$S_{\mathrm M}$}{+2}{Periodic neuron outputs explain parity errors, leaving conversion to cyclic answers unresolved}{8--11}%
}{%
  \Untested{E}{Dimension chosen by test-set intervention accuracy}{3,19--20,25}
  \Untested{R}{Subspaces compared across tasks only}{3,6,27}%
}

\RatingStudy{kantamneni2025trigonometry}{https://arxiv.org/pdf/2502.00873v1}{%
  \Rated{I}{+1}{A helix fitted without numbers ending in 3 places them in order}{12,14}
  \Rated{SC}{+3}{Order, periodicity and arithmetic replacements agree with the fitted helix}{3--5,12,14}
  \Rated{N}{+2}{Removing helix components disrupts addition across GPT-J layers}{4--5,16}
  \Rated{$S_{\mathrm C}$}{+3}{Helix replacements increase the clean answer's logit on corrupted prompts across three models}{4--5,15--16}
  \Rated{$S_{\mathrm M}$}{+2}{Helix fits partly explain GPT-J components. The operation producing the sum helix is unknown}{5--8,22}%
}{%
  \Untested{D}{Helix predicts activations from labels}{3--4,16}
  \Untested{E}{Comparisons test reconstruction and patching}{3--5}
  \Untested{R}{Shared periods without direction alignment}{3,5,12}%
}

\RatingStudy{makelov2023subspace}{https://proceedings.iclr.cc/paper_files/paper/2024/file/70b8505ac79e3e131756f793cd80eb8d-Paper-Conference.pdf}{%
  \Rated{D}{+1}{Residual projections separate name positions. The split is unspecified}{29}
  \Rated{R}{+2}{Different head subsets yield similar residual-stream directions}{7,17,23}
  \Rated{N}{+1}{Ablating the residual direction changes attention and predictions on selected examples}{7,23--25}
  \Rated{$S_{\mathrm C}$}{+3}{Swaps change name and fact predictions. Fact directions are fitted per pair}{4--6,8--9}
  \Rated{$S_{\mathrm M}$}{\pm 3}{MLP edits recruit dormant pathways. The residual direction carries name-position information during ordinary computation}{2--9,23--25}%
}{%
  \Untested{E}{Patch effects compared without predictive costs}{4--6,8--9}
  \Untested{I}{Cross-template patching tests transfer of intervention effects}{6--7,15--16}
  \Untested{SC}{Pathways tested without a target relation}{2--4,7}%
}

\RatingStudy{zhou2024fourier}{https://proceedings.neurips.cc/paper_files/paper/2024/file/2cc8dc30e52798b27d37b795cc153310-Paper-Conference.pdf}{%
  \Rated{SC}{+3}{Low-frequency logits track magnitude and high frequencies track residues. Filtering yields the predicted errors}{3--6,22--23}
  \Rated{N}{+3}{Removing selected frequencies from attention or MLPs induces the predicted numerical errors}{5--6,15--17}
  \Rated{$S_{\mathrm M}$}{+2}{Frequency decomposition predicts component contributions and ablation errors}{3--6,22--23}%
}{%
  \Untested{D}{Held-out accuracy evaluates the LM}{2--5,24}
  \Untested{E}{Pretraining comparisons measure task accuracy}{7--9}
  \Untested{R}{Spectra recur without direction comparisons}{7--9,18--21}
  \Untested{I}{Similar spectra across formats without a frozen predictor or aligned subspaces}{7--9,18--21}
  \Untested{$S_{\mathrm C}$}{Filtering sets no counterfactual sum}{5--6,15--17}%
}
\bottomrule
\end{tabularx}
\end{table}
\endgroup

\clearpage
\twocolumn

\onecolumn
\appendixsection{Online Description Length of Numerical Probes}
\label{sec:probe-mdl}

Figure~\ref{fig:decodability}d varies method-specific tuning quantities.
To compare its 73 settings on a common scale, we use online coding \citep{voita2020information} to measure the cost of transmitting the same 800 training labels for the Llama-3.1-8B layer-10 centroids (Appendix~\ref{sec:numerical-probe-setup}).
The sender and receiver share the centroids, their order, and the fitting procedure.
The first three labels use a uniform distribution over the 1,000 integers from 0 through 999, at 9.97 bits per value.
For each subsequent block, both parties fit the probe using labels already transmitted.
A label $v$ with centroid $h$ then costs $-\log_2 q(v\mid h)$ bits under the probe's predictive distribution $q$.

We compare two ways to construct $q$.
The first scores candidate values by negative squared distance from the scalar prediction for ridge and PLS, cosine similarity to the predicted code for circular regression, and logits for circular classification.
The second scores each candidate by the negative absolute difference from the probe's decoded integer, using the same rule for all four methods.
Both models use a temperature-scaled softmax mixed with 1\% uniform probability.
At each fitting prefix, we hold out the last fifth (at least one label), fit on the other labels, and choose the temperature that minimizes codelength on the held-out labels.
We then refit the probe on the full prefix and use that temperature to code the next block.
The data archive documents the block schedule, calibration grid, and random seeds for this analysis (Appendix~\ref{sec:reproducibility}).

Under both probability models, the minimum codelength for each circular probe is lower than for either scalar probe (Table~\ref{tab:probe-mdl}).
Circular classification gives the shortest code with probe-specific scores, while circular regression gives the shortest code under the common model based on absolute numerical error.
The reported lengths are conditional on the probe setting.
A uniform code for a setting selected within a method adds at most $\log_2 24$ bits for the full sequence, about 0.006 bits per value.

\begin{table}[H]
\centering
\small
\begin{tabular}{llrrr}
\toprule
Probe & Setting & \multicolumn{2}{c}{Bits/value} & Test MAE \\
 & & Scores & Numerical error & \\
\midrule
Scalar ridge & $\lambda=0$ & 6.41\,$\pm$\,0.01 & 6.37\,$\pm$\,0.04 & 9.83 \\
Scalar PLS & $k=32$ & 6.38\,$\pm$\,0.01 & 6.36\,$\pm$\,0.02 & 9.36 \\
Circular reg. & $d=4096$ & 4.65\,$\pm$\,0.01 & 4.56\,$\pm$\,0.10 & 0.79 \\
Circular reg. & $d=10$ & 5.66\,$\pm$\,0.07 & 3.78\,$\pm$\,0.04 & 1.63 \\
Circular cls. & $d=10$ & 4.24\,$\pm$\,0.07 & 4.50\,$\pm$\,0.24 & 1.14 \\
\bottomrule
\end{tabular}

\caption{Mean online codelength and sample standard deviation across three shared orderings of the 800 training labels.
For each probe, the table includes the settings that minimize mean codelength under either probability model.
$\lambda$ is the ridge penalty, $k$ the PLS component count, and $d$ the circular-code dimension.
For test MAE, we refit each probe on all 800 training values and evaluate it on the 100 test values.}
\label{tab:probe-mdl}
\end{table}

\twocolumn

\clearpage
\appendixsection{Numerical Probe Design and Transfer}
\label{sec:numerical-probe-setup}

\paragraph{Llama-3.1-8B setup.}

For Figure~\ref{fig:decodability}c, we use 4096-dimensional FP16 residual activations after the tenth Transformer block (hidden-state index 10) of the \href{https://huggingface.co/meta-llama/Llama-3.1-8B}{Llama-3.1-8B base model}.
For each right operand $s\in\{0,\ldots,999\}$, we average 20 activations at its last token in queries \texttt{$x$+$s$=}.
Each query follows three fixed demonstrations, \texttt{123+726=849}, \texttt{909+4=913}, and \texttt{52+738=790}.
We vary the left operand $x$ over
\begin{multline*}
\{0,1,2,3,5,8,13,21,34,55,89,144,\\
233,377,486,610,731,812,900,999\}.
\end{multline*}

The value-disjoint split (seed 1729) assigns 800 centroids to training, 100 to development, and 100 to test.
We fit all four probes on the training centroids and report mean and median absolute error, exact accuracy, and $R^2$ on the test centroids.
In $R^2=1-\mathrm{MSE}/\operatorname{Var}(v)$, $\operatorname{Var}(v)$ is the population variance of the test values.
Figure~\ref{fig:decodability}c gives 95\% percentile intervals from 10,000 paired resamples of the test values (seed 20261013), with the split and fitted probes held fixed.
The reproducibility archives contain the fitting settings and all 400 test predictions (Appendix~\ref{sec:reproducibility}).

We round scalar ridge ($\lambda=0.552$) and PLS (16 components, no feature scaling) predictions to the nearest integer and clip them to $[0,999]$.
Circular regression fits a linear map to the fixed code $\phi(v)$, with components $\sin(v\omega_j)$ and $\cos(v\omega_j)$ for $j=0,\ldots,4$ and $\omega_j=1000^{-j/5}$.
We select the value whose code has greatest cosine similarity to the prediction.
The circular classifier projects activations and fixed codes into a shared 100-dimensional score space and selects the highest-scoring value.
We train it with learning rate .01, weight decay .001, batch size 256, and seed 1729.
Early stopping uses 10\% of the training centroids, patience 20, and a limit of 1,000 epochs. The fit stops after 117 epochs.

\paragraph{Circular-component prediction.}

Figure~\ref{fig:decodability}b plots $((\hat v_{\rm ridge}-499.5)/499.5,\hat c,\hat s)$, where $\hat v_{\rm ridge}$ is the scalar ridge prediction and $\hat c,\hat s$ are the cosine and sine predictions at angular frequency $\omega_3$ (period about 396).
The display uses all 1,000 values, including the 800 used for fitting, with an orthographic camera and uniform zoom to preserve linear scales.

\begin{figure*}[t]
\centering
\includegraphics[width=\textwidth]{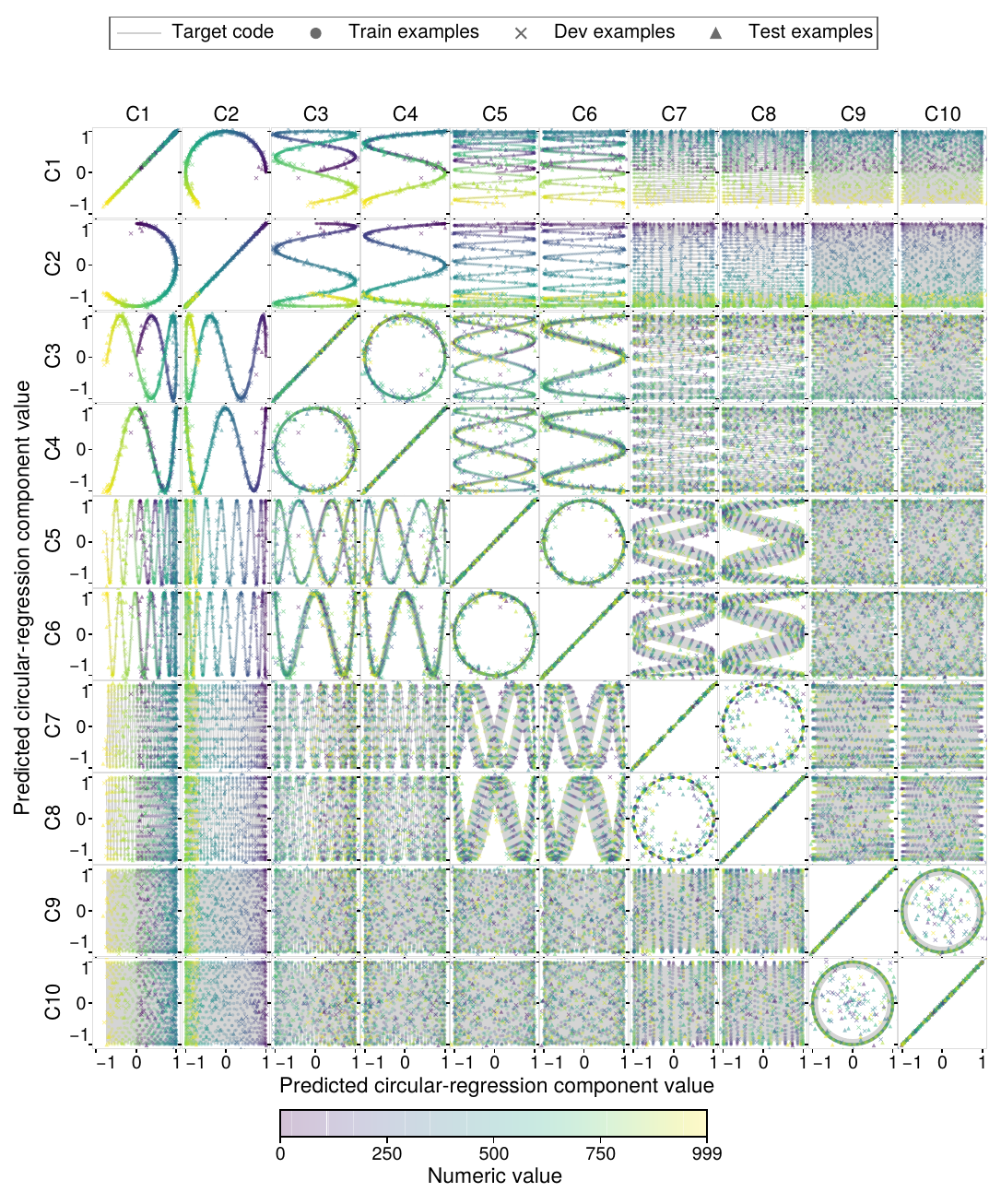}
\caption{Low decoding error coexists with large errors in high-frequency components.
Gray curves show the fixed code for 0--999 and points give circular-regression predictions for 800 training, 100 development, and 100 test values (Figure~\ref{fig:decodability}).
The axes show $[-1.1,1.1]$ and the statistics use unclipped predictions.}
\label{fig:circular-components}
\end{figure*}

Figure~\ref{fig:circular-components} orders the ten components predicted by circular regression on centroids from $\omega_4$ to $\omega_0$, with sine first in each pair.
The fit gives test MAE 1.63 and numerical $R^2>.9999$.
On the same test centroids, component $R^2$ ranges from .896 to .997 for C1--C8 and is about $-1.48$ for C9 and C10.
Figure~\ref{fig:numerical-sufficiency-atlas}b shows C1 and C3 from the individual-prompt fit used for steering.

\paragraph{Prompt variants and parsed outputs.}
\label{app:prompt-style-examples}

Table~\ref{tab:prompt-style-examples} shows the five prompt variants with exact and incorrect numerical outputs from cached Llama-3.2-1B development cases in the tuning sweep.

\begin{table*}[t]
\centering
\small
\setlength{\tabcolsep}{3pt}
\renewcommand{\arraystretch}{1.08}
\begin{tabularx}{\textwidth}{@{}>{\raggedright\arraybackslash}p{0.08\textwidth}>{\raggedright\arraybackslash}p{0.09\textwidth}>{\raggedright\arraybackslash}p{0.09\textwidth}>{\raggedright\arraybackslash}X>{\raggedright\arraybackslash}p{0.09\textwidth}@{}}
\toprule
Case & Source value & Expected output & Prompt shown to model & Output \\
\midrule
\multicolumn{5}{@{}l}{\textbf{Addition Formula}: $s + x = y$; $x + s = y$}\\
correct & $s=87$ & $y=95$ & 279+3=282; 92+851=943; 599+283=882; 8+87= & 95 \\
wrong & $s=455$ & $y=514$ & 590+48=638; 402+339=741; 43+931=974; 59+455= & 614 \\
\addlinespace[0.25em]
\multicolumn{5}{@{}l}{\textbf{Addition Verbalized}: The result of $s$ plus $x$ is $y$; The result of $x$ plus $s$ is $y$}\\
correct & $s=87$ & $y=95$ & The result of 8 plus 87 is  & 95 \\
wrong & $s=183$ & $y=219$ & The result of 183 plus 36 is  & 19 \\
\addlinespace[0.25em]
\multicolumn{5}{@{}l}{\textbf{Subtraction Formula}: $s - x = y$; $x - s = y$}\\
correct & $s=87$ & $y=74$ & 279-189=90; 848-738=110; 54-29=25; 87-13= & 74 \\
wrong & $s=274$ & $y=12$ & 788-710=78; 133-24=109; 917-916=1; 286-274= & 112 \\
\addlinespace[0.25em]
\multicolumn{5}{@{}l}{\textbf{Subtraction Verbalized}: The result of $s$ minus $x$ is $y$; The result of $x$ minus $s$ is $y$}\\
correct & $s=87$ & $y=65$ & The result of 152 minus 87 is  & 65 \\
wrong & $s=194$ & $y=193$ & The result of 194 minus 1 is  & 3 \\
\addlinespace[0.25em]
\multicolumn{5}{@{}l}{\textbf{Copying}: $s = y$}\\
correct & $s=121$ & $y=121$ & 643 = 643; 2 = 2; 431 = 431; 121 =  & 121 \\
\bottomrule
\end{tabularx}
\caption{The five prompt variants place the source value $s$ in different arithmetic and textual contexts; $y$ is the expected output.
Examples are Llama-3.2-1B development cases from the complexity sweep.
The displayed continuations parse directly as the numbers used for evaluation.}
\label{tab:prompt-style-examples}
\end{table*}

\paragraph{Probe-specific tuning.}
\label{sec:probe-capacity}

\begin{figure*}[t]
    \centering
    \captionsetup{skip=6pt}
    \includegraphics[width=\textwidth]{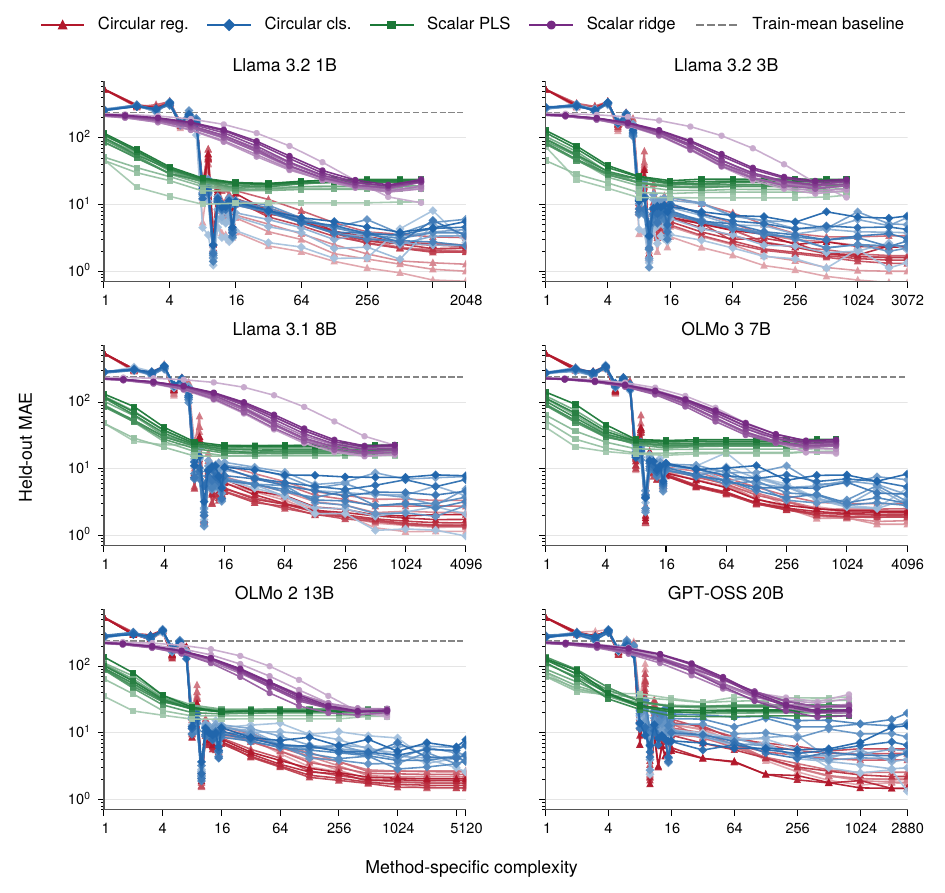}
    \caption{Decoding error varies across settings within each probe method.
    Curves show held-out MAE at the probed token across eleven relative layers, averaged over five prompt variants on the fixed value-disjoint split.
    Lighter traces mark shallower layers and the dashed line marks the training-mean baseline.
    The horizontal axis gives ridge effective degrees of freedom, PLS components, or circular-code dimension.
    Appendix~\ref{sec:probe-mdl} compares methods by online codelength.}
    \label{fig:probe-capacity-paths}
\end{figure*}

The tuning sweep (Figure~\ref{fig:probe-capacity-paths}) uses Llama 3.2 (1B and 3B), Llama 3.1 (8B), OLMo 3 (7B), OLMo 2 (13B), and GPT-OSS 20B.
The eleven relative layers span the embedding output (0) through the final block (1) in steps of .1.
Ridge effective degrees of freedom are $\sum_j s_j^2/(s_j^2+\lambda)$ for singular values $s_j$ of the centered training activation matrix and penalty $\lambda$.

We refit the probes for Figure~\ref{fig:decodability}d using the centroids and split from panel (c). For the ten-dimensional classifier, MAE is 1.09 in (d) and 1.14 in (c).
For each model, layer, and method, we locate the minimum of the displayed test curve.
The median setting at this minimum is about 400 effective degrees of freedom for ridge and 16 components for PLS.
The median minimum MAEs are 2.45 for circular classification and 1.74 for circular regression. The respective median code dimensions at the minima are 10 and 1024.
The classifier's learned projection stays at width 100.

\paragraph{Transfer across prompt variants.}

\begin{figure*}[t]
\centering
\captionsetup{skip=6pt}
\includegraphics[width=\textwidth]{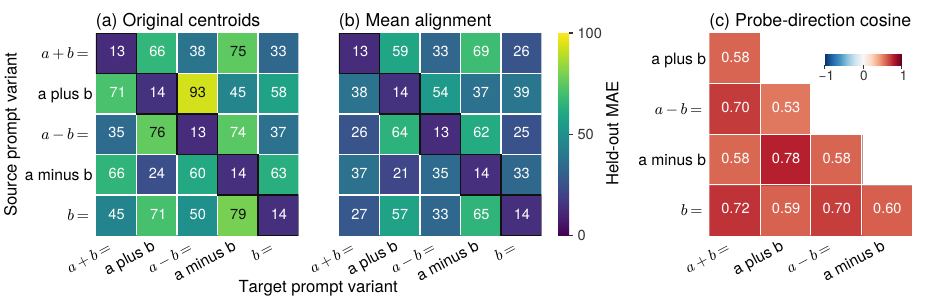}
\caption{Transfer errors drop after mean alignment and exceed within-variant errors.
Panels (a) and (b) give held-out MAE before and after alignment. Outlines mark within-variant errors.
Alignment uses target training activations and freezes the source direction and gain.
Panel (c) compares separately fitted PLS directions by cosine similarity.
Cells average six models and eleven layers on the 800/100/100 value-disjoint split.}
\label{fig:prompt-family-pls-transfer}
\end{figure*}

For each variant, we average activations over all available contexts for each value and fit PLS on these centroids (Figure~\ref{fig:prompt-family-pls-transfer}).
We use the sweep's models, layers, and value split, replacing Llama 3.1 8B with Llama 3 8B.
Mean alignment subtracts each variant's mean over the 800 training centroids and adds the average of the five means, keeping the source direction and gain fixed.
The direction comparison uses the cosine between independently fitted unit directions, counting each pair of variants once.

\paragraph{Context averaging.}

\begin{figure*}[p]
\centering
\includegraphics[width=\textwidth]{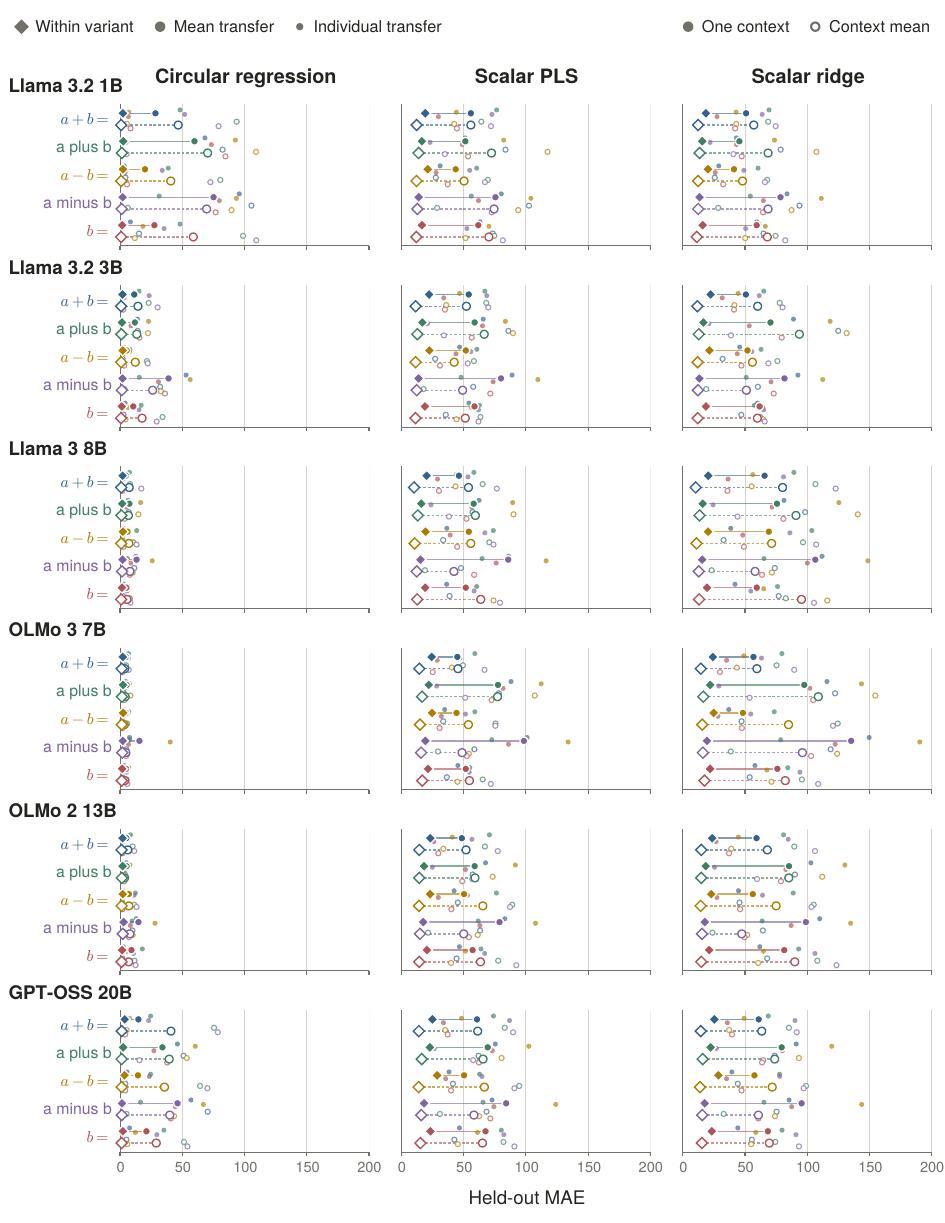}
\caption{Averaging contexts lowers mean within-variant error for each probe method, with a transfer gap in both conditions.
Rows identify models and columns identify probe methods.
Filled marks show errors from one context per value and open marks from mean activations.
Diamonds mark within-variant MAE. Small circles show the four transfer errors, using the colors of the test variants shown at left. Large circles give their mean.
Each error is averaged over eleven relative layers on the same value-disjoint split.
Settings selected on single-context within-variant development data are held fixed between conditions.}
\label{fig:prompt-style-transfer}
\end{figure*}

Figure~\ref{fig:prompt-style-transfer} compares errors for circular regression, PLS, and ridge using one deterministic context per value or the transfer test's centroids.
We use that test's models, layers, and split in both conditions, with settings fixed at those selected on single-context development examples from the training variant.
Mean within-variant MAE falls from 14.1 to 9.5 and mean transfer MAE rises from 49.9 to 50.6.

\paragraph{Steering design and accuracy.}

Figure~\ref{fig:numerical-sufficiency-atlas}a--c uses layer-10 activations from Llama-3.1-8B at the source-number token (revision \texttt{d04e592b}, FP16, eager attention).
On the split above, we fit scalar ridge and circular regression on individual prompts for the 800 training values.
We use these fits for decoding and steering on the same 100 development prompts. The decoding rules above give MAEs of 19.1 and 1.78, respectively.

\begin{samepage}
Replacing operand $s$ with $t$ gives the expected sum $x+t$ for the other operand $x$.
The three demonstrations vary by prompt. We edit the left operand in 51 prompts and the right in 49.
Each prompt has 20 replacements across ten displacement ranges from 1 to 500, giving 2,000 shared cases.
Exact accuracy requires the top-1 continuation to equal $x+t$. Lenient accuracy allows an absolute error of at most 10. Nonnumeric continuations fail both criteria.
\par
\end{samepage}

Centroid shifts add the difference between the target and source centroids, each computed over the 20 values listed for $x$.
The PCA shift projects this difference into a 64-dimensional subspace we fit on all 1,000 centroids, including development and test values.
Exact accuracy is 99.75\% for the PCA shift, 99.90\% for the full centroid shift, and 99.95\% for replacement with the matched counterfactual activation.

Figure~\ref{fig:numerical-sufficiency-atlas}c gives 95\% percentile intervals from 10,000 paired resamples of the source prompts (seed 1729), holding the fits and all twenty targets per prompt fixed.
For zero successes, all resamples give zero, so the figure reports the observed count alone.

\paragraph{Probe-derived edits.}
\label{sec:numerical-probe-geometry}

For row activation $h\in\mathbb{R}^{1\times d}$, circular regression predicts $z(h)=hW+b$ with $W\in\mathbb{R}^{d\times 10}$.
To set the prediction at $h_s$ to $\phi(t)$, we add
\begin{equation}
 \Delta h=\bigl[\phi(t)-z(h_s)\bigr]W^{+},
\end{equation}
where $W^{+}$ is the Moore--Penrose pseudoinverse.
When $W$ has full column rank, this prediction-corrected edit is the minimum-norm change that sets the predicted code to $\phi(t)$. Scalar probes use the same construction with one output.
Replacing the bracket by $\phi(t)-\phi(s)$ gives a label-difference edit that preserves the source prediction error.

After we apply the prediction-corrected edits in FP16, both probes decode the requested operand in all 2,000 cases.
With label-difference edits, the scalar probe decodes the requested operand in 31 of those cases and the circular probe in 704.
The model produces no correct sums in any of the four combinations.
Both edits preserve the source component in the probe's null space, which can affect computation (Appendix~\ref{sec:geometric-illustrations}).

\FloatBarrier

\clearpage
\appendixsection{Geometry of Probe-Derived Edits}
\label{sec:geometric-illustrations}

In Figure~\ref{fig:numerical-sufficiency-atlas}d,e, edits match the target probe predictions and preserve an activation component that determines the downstream output.
We use row activation vectors, as in Appendix~\ref{sec:numerical-probe-geometry}.

\paragraph{Circular-code matching in Figure~\ref{fig:numerical-sufficiency-atlas}d.}
The illustrated helix segment is
\begin{equation}
h(t)=(\cos(\pi t/2),\sin(\pi t/2),t),\quad 0\leq t\leq1.
\end{equation}
The linear projection $P(x,y,z)=(x,y)$ yields a circular code, decoded as $d(x,y,z)=2\operatorname{atan2}(y,x)/\pi$; downstream computation uses $F(x,y,z)=z$.
The decoded value and downstream output both equal $t$ on the original segment.
Editing the circular components from source $h(0)=(1,0,0)$ to those of target $h(1)=(0,1,1)$ gives $h'=(0,1,0)$.
The edit matches the target code and predicts $d(h')=1$, but retains the source output $F(h')=0$.

\paragraph{Combining property edits in Figure~\ref{fig:numerical-sufficiency-atlas}e.}
The surface is $h(u,v)=(u,v,uv)$ for $0\leq u,v\leq1$, with property probes $P(x,y,z)=(x,y)$ and downstream output $F(x,y,z)=z$.
From source $h(0,0)=(0,0,0)$, the individual displacements $(1,0,0)$ and $(0,1,0)$ reach valid surface activations with the respective property set to 1.
Their sum yields $(1,1,0)$: both properties match the joint target $h(1,1)=(1,1,1)$, but the output is still 0 instead of 1.
Reaching the joint target requires the interaction term in the third component.

\paragraph{Projection and the minimum-norm edit.}
Let $P\in\R^{d\times k}$ be the probe matrix with $k<d$ and pseudoinverse $P^+$, and let $Q=PP^+$ project onto the column space of $P$.
For source and target activations $h_s$ and $h_t$, the minimum-norm edit that matches the target projection gives
\begin{equation}
\begin{split}
h'&=h_s+(h_tP-h_sP)P^+\\
  &=h_tQ+h_s(I-Q).
\end{split}
\label{eq:projection-edit}
\end{equation}
Here $I$ is the identity. The edit retains the source component in the probe's null space, so $h'-h_t=(h_s-h_t)(I-Q)$.
Matching the projection guarantees equal behavior when $F(h)=G(hP)$ on the edited and target states.
Dependencies on the retained component can change the outcome.
For an affine probe $hA+b$, Equation~\eqref{eq:projection-edit} holds with $P=A$ because the bias cancels in the target-minus-source difference.

\appendixsection{Number-Property Experiments}
\label{sec:numerical-control-dimension}

We fit the probes and subspaces for decoding, deletion, and coefficient prediction on one addition-formula prompt per value.
The fits use Llama-3.1-8B layer-10 activations at the last token of the source numeral and the split sizes in Appendix~\ref{sec:numerical-probe-setup}.
The archives provide configurations and observations for reproduction, including saved generations for individual property control (Appendix~\ref{sec:reproducibility}).

\paragraph{Property decoding and deletion.}
\label{sec:number-property-geometry}
For each ridge classifier in Figure~\ref{fig:number-property-accessibility-main}a, we select the penalty by development balanced accuracy.
Of ten value-disjoint splits, we report those whose test set contains every training class (six for digit count, eight for distinct-digit count, and ten otherwise).

For deletion, we fit a rank-41 subspace for each split as described below.
We project the difference between the source-token activation and the mean activation over training values onto that subspace, then subtract the projection from the source-token activation.
The controls repeat this procedure with subspaces of equal rank fitted to shuffled labels (Figure~\ref{fig:causal-use}c).
Seven tasks use 1,000 prompts each (639 distinct source values overall).
We average control runs' accuracies by split, task, and value, weighting prompts equally.
With fixed bases, we compute 95\% percentile intervals from 2,000 resamples clustered by source value across splits.

\paragraph{Coefficient prediction.}
\label{sec:property-coefficient-control}
We center and normalize each block of magnitude or one-hot categorical targets on the training values, giving a 68-column matrix of rank 41.
To build the subspace one direction at a time, we fit one rank-one probe per property to residual activations from a deterministic 80\% subset of the 800 training values.
On the other 20\%, we select the probe with the lowest relative squared error on its target block.
We refit the selected probe on all 800 values, label its direction by property, and project out that direction before fitting the next one.

Both comparisons in Figure~\ref{fig:numerical-sufficiency-atlas}f use the subspace fitted on the first split.
For the independent edit in Section~\ref{sec:sufficiency}, we sum coefficient changes predicted from each property's source and target labels.
To edit magnitude, we invert a calibrated predictor to obtain a shift along the first PLS direction.
At the edited site, we call the matched target activation minus the source activation an \emph{exact patch}.
Projection into the property subspace retains 53\% of its squared norm on average.
Joint ridge and radial basis function (RBF) kernel ridge predict its subspace coefficients from the projected source activation and both label sets.
We fit both predictors on 60 source prompts, select by coefficient error on 20, and refit on all 80. We test 20 replacements per held-out prompt (400 edits).
Target values recur across partitions, and edit norms differ among methods.
RBF kernel ridge produces the intended sum in 318 of 400 cases.

\paragraph{Selective parity interventions.}
\label{sec:property-reasoning}
For Llama's ten-shot classification prompts, we fit the parity direction on 800 numerals and edit the query numeral after block 9 (zero-based).
Development selection gives an edit scale of $\alpha=16$ (mean edit norm 7.74). We evaluate 100 initially correct test prompts against a norm-matched random direction.
At the same edit norm, directions fitted on addition prompts yield zero contradictions and 50 coherent numeral changes.

Qwen3.6-27B receives zero-shot prompts requesting the odd numerals in input order from lists of ten. We add a direction fitted to disjoint training values at the target's final digit after zero-based block 19.
On 30 development lists we choose $\alpha=12$ by exact counterfactual-set accuracy, requiring at least 98\% untargeted membership accuracy and 98\% of outputs to contain only input numerals.
We compare random, reversed, and delimiter edits at the same norm on 50 initially correct test lists (Figure~\ref{fig:number-property-accessibility-main}b,c).

\subsection{Individual Property Control}
\label{sec:individual-property-control}

For each of the nineteen properties, we ask both models to add zero and report the resulting numeral's class or select members of a class from up to ten inputs.
Copying prompts include four training demonstrations per class for binary properties and two otherwise. Lists draw from the target numeral's partition and balance membership where possible.
Edits flip binary classes or advance multiclass labels cyclically. Success preserves the copied numeral and gives the target label, or changes only its list membership and preserves order.

We stratify the integers 0--999 by class into three approximately 80/10/10 splits, with every class in each partition. For $K$ classes, development and test caps per class are $\lceil60/K\rceil$ and $\lceil100/K\rceil$.
We fit class-balanced ridge probes separately on property instructions and addition formulas of the form \texttt{92+n=}, selecting the penalty by development balanced accuracy.
At the target numeral's final token, we add a scaled difference between target- and source-class weights.

\begin{table}[t]
\centering
\fontsize{8.2}{9.5}\selectfont
\setlength{\tabcolsep}{2pt}
\begin{tabular}{@{}lrrrrr@{}}
\toprule
Property & Success & 95\% CI & Control & $N$ & Splits \\
\midrule
\textbf{Parity} & 97.6 & 95.8--99.3 & 1.4 & 299 & 3/3 \\
\textbf{Primality} & 92.2 & 89.2--94.9 & 0.0 & 199 & 3/3 \\
\textbf{Divisible by 3} & 86.2 & 81.6--90.4 & 16.7 & 247 & 3/3 \\
Divisible by 4 & 96.0 & 91.0--100.0 & 3.0 & 74 & 1/3 \\
\textbf{Divisible by 5} & 68.5 & 62.8--74.2 & 0.0 & 209 & 3/3 \\
Divisible by 6 & 33.7 & 27.6--39.7 & 0.0 & 199 & 3/3 \\
Divisible by 8 & 82.9 & 66.2--94.7 & 0.0 & 42 & 1/3 \\
\textbf{Divisible by 10} & 15.0 & 7.8--23.1 & 0.0 & 180 & 3/3 \\
Divisible by 25 & 48.5 & 24.1--68.2 & 0.0 & 67 & 2/3 \\
Residue mod 3 & \multicolumn{4}{c}{Baseline failed} & 0/3 \\
Residue mod 4 & \multicolumn{4}{c}{Baseline failed} & 0/3 \\
Units digit & 40.3 & 35.0--45.4 & 0.0 & 290 & 3/3 \\
Tens digit & \multicolumn{4}{c}{Baseline failed} & 0/3 \\
Hundreds digit & 28.9 & 24.3--33.4 & 33.5 & 299 & 3/3 \\
Digit count & 2.1 & 0.5--4.3 & 16.7 & 84 & 2/3 \\
Distinct digit count & \multicolumn{4}{c}{Baseline failed} & 0/3 \\
Contains zero & 7.4 & 3.9--11.5 & 0.0 & 204 & 3/3 \\
\textbf{Repeated digits} & 76.9 & 70.1--83.1 & 14.5 & 226 & 3/3 \\
\textbf{Palindrome} & 93.2 & 87.6--97.5 & 32.4 & 175 & 3/3 \\
\bottomrule
\end{tabular}
\caption{Selective control in Qwen's list task with explicit predicates.
Rates (\%) average over source classes and qualifying splits among initially correct cases.
Control is the largest mean among reversed, random, and delimiter edits. $N$ counts eligible test cases.
Bold marks properties for which both class transitions exceed every control in all three splits.}
\label{tab:individual-property-control}
\end{table}

A split qualifies when the unedited model achieves at least 90\% exact factual accuracy and 95\% parse coverage on development cases, averaging each measure equally over source classes.
Per task and fitting context, we choose an edit norm from $\{1,2,4,8,16\}$ and a site from the three best layers by development probe accuracy plus zero-based block 9 for Llama or 19 for Qwen.
We maximize class-averaged success on initially correct development cases.
An identity check requires copies to preserve the input numeral and lists to contain only distinct input numerals.
If any candidate passes this check on at least 95\% of all development cases (averaged equally over classes), we select among those candidates.
Reversed, orthogonal random, and delimiter edits use the same nominal norm.

On initially correct test cases, we average equally over source classes and then qualifying splits. Pointwise 95\% percentile intervals use 2,000 resamples clustered by numeral across splits and stratified by class, with directions fixed. We discard resamples with empty class--split denominators.
For digit count, the rarest class has one test numeral per split, and 980 resamples contribute to its interval.

One instruction format specifies class labels and property definitions. The other states the predicates directly.
Both formats use the same cases and directions, with separate development selection.
Qwen qualifies in 9 of 57 list settings with class labels and 39 with explicit predicates. Table~\ref{tab:individual-property-control} reports results for explicit predicates and directions fitted on property instructions. All reported settings meet the development identity threshold.
For the units digit, the lowest class rate in each split averages 3.3\%.
Llama's list baseline fails for every property in both formats. In copying, Llama's edits control primality and divisibility by 25, while Qwen's parity edits yield zero successes.

\FloatBarrier

\subsection{Edits for Held-Out Targets}
\label{sec:held-out-target-edits}

In the second row of Figure~\ref{fig:numerical-sufficiency-atlas}f, we compare independent and joint prediction at matched edit norms. We fit both to the coefficients of the same exact patches.
The independent regressions predict each coefficient from the source and target labels of the property used to fit its direction. The joint ridge regression uses all property labels for each coefficient.
We fit on 1,462 activation differences from 80 source prompts and select the ridge penalty by coefficient error on 355 differences from 20 further prompts. Both sets exclude the 100 test target values.
We test ten of them for each of 100 new source prompts and scale each edit to the $L_2$ norm predicted by joint ridge from labels alone.

Joint prediction raises exact accuracy from 51.4\% to 61.9\%, a gain of 10.5 percentage points (95\% paired interval, 7.2--13.8).
Can the source activation improve edits predicted from property labels alone?
We fit PCA on the training source activations. Adding the first 32 component scores raises accuracy to 57.2\% for independent prediction and 64.9\% for joint prediction.

\subsection{Selecting Edits Using the Requested Sum}
\label{sec:sum-guided-search}

We search eight rank-41 subspaces. These include the property fit, the leading principal components of the same training activations, and three sets of orthonormalized Gaussian directions.
For three other fits, we permute whole sets of labels across training values.
The exact patch bounds the edit's $L_2$ norm and its estimated effect on numeric-token probabilities (local Fisher metric).
We maximize the requested sum's log probability among 1,000 numeric tokens with 60 Adam steps from zero and 60 from the projected patch.

Each of 100 source prompts contributes 20 replacements. Over the full vocabulary, the requested sum ranks first in 1,988 of 2,000 cases with the property fit (1,989 in the original run) and in 1,995 with principal components.
The paired difference is $-0.35$ percentage points (95\% interval, $-1.00$ to $+0.15$).
Fits to shuffled labels average 89.7\% accuracy, 9.7 points below the property fit (8.3 to 11.3). Each random subspace yields one or two correct sums.
For these searches and both comparisons in Figure~\ref{fig:numerical-sufficiency-atlas}f, 95\% percentile intervals use 10,000 paired resamples of source prompts, keeping their replacements together and all fits fixed.

\appendixsection{Models, Software, and Reproducibility}
\label{sec:reproducibility}

Table~\ref{tab:experimental-models} lists the eight checkpoints we use.

\begin{table}[H]
\centering
\small
\setlength{\tabcolsep}{3pt}
\renewcommand{\arraystretch}{1.08}
\begin{tabularx}{\linewidth}{@{}>{\raggedright\arraybackslash}p{.46\linewidth}>{\raggedright\arraybackslash}X@{}}
\toprule
Model & Reference \\
\midrule
Llama 3 8B & \citet{grattafiori2024llama} \\
Llama 3.1 8B & \citet{grattafiori2024llama} \\
Llama 3.2 1B & \citet{meta2024llama32} \\
Llama 3.2 3B & \citet{meta2024llama32} \\
OLMo 2 13B & \citet{teamolmo2025olmo2} \\
OLMo 3 7B & \citet{teamolmo2026olmo3} \\
GPT-OSS 20B & \citet{openai2025gptoss} \\
Qwen3.6-27B & \citet{qwen2026qwen36} \\
\bottomrule
\end{tabularx}
\caption{Model checkpoints for the numerical experiments.
The Llama models use their respective Community Licenses, and the other models use Apache~2.0.}
\label{tab:experimental-models}
\end{table}

\paragraph{Libraries.}
We run the models with PyTorch \citep{paszke2019pytorch} and Hugging Face Transformers \citep{wolf2020transformers}.
Probe fitting and analysis use scikit-learn \citep{pedregosa2011scikit}, NumPy \citep{harris2020numpy}, and SciPy \citep{virtanen2020scipy}.
We summarize and plot the results with pandas \citep{mckinney2010pandas} and Matplotlib \citep{hunter2007matplotlib}.

\paragraph{Code and data.}
The \href{https://github.com/bheinzerling/linear-representation-hypothesis}{reproducibility archives on GitHub} contain the observations and scripts for reproducing the analyses.
They document the configurations, checkpoint identifiers, and available revisions for rerunning the experiments.
We release the analysis code under the MIT license and the derived data and annotations under CC BY 4.0.

\paragraph{Computational resources.}
We estimate about 60 accelerator-hours for running and developing the experiments and about 100 CPU core-hours for analysis.

\end{document}